\documentclass[10pt,conference,letterpaper]{IEEEtran}
\usepackage[T1]{fontenc}
\usepackage{amsmath,amssymb,amsthm}
\usepackage{graphicx,booktabs}
\usepackage{array,tabularx,colortbl,longtable}
\usepackage{xcolor}
\usepackage{placeins}
\usepackage{cite}
\usepackage[hyphens]{url}
\usepackage[compatibility=false,font=small,labelfont=normalfont,hypcap=false]{caption}
\usepackage{microtype}
\definecolor{linkblue}{rgb}{0.10,0.31,0.54}
\usepackage[breaklinks,colorlinks,allcolors=linkblue]{hyperref}
\newtheorem{prop}{Proposition}[section]
\renewcommand{\paragraph}[1]{\par\addvspace{5pt}\noindent\textbf{#1}\space\ignorespaces}
\graphicspath{{src/fig/}}
\newcolumntype{Y}{>{\raggedright\arraybackslash}X}
\newcommand{\tableheadcell}[2][1]{%
  \raisebox{\dimexpr2pt-0.5\height+0.5\depth\relax}%
    [\dimexpr5pt*#1+2pt\relax][\dimexpr5pt*#1-2pt\relax]{\shortstack{#2}}}
\newcommand{\tableheadspan}[1]{%
  \raisebox{\dimexpr-5pt-0.5\aboverulesep-0.5\belowrulesep-0.5\cmidrulewidth\relax}%
    [0pt][0pt]{#1}}

\newcommand{\thetitle}{Identifying Embodiment Gaps as Context \\ for Cross-Embodiment Robotic Policy Learning}
\title{\thetitle}
\newcommand{\affmark}[1]{\raisebox{0.55ex}{\fontsize{7.5}{8}\selectfont #1}}
\newcommand{\dagmark}{\textdagger}
\author{%
  \begin{minipage}{0.98\textwidth}
  \normalfont\centering
  \fontsize{11}{14}\selectfont
Zhaolong~Shen\affmark{1,2,3}\quad Chenyu~Su\affmark{4}\quad Xiaopeng~LIN\affmark{3,5}\quad Shijie~Lian\affmark{2,3,6}\quad Bin~Yu\affmark{2,3,7}\quad Haipeng~Cao\affmark{1,2,3} \\[2pt]
  Zishen~Zhuang\affmark{1}\quad Cong~Huang\affmark{2,8}\quad Kai~Hu\affmark{3}\quad Zhirui~Zhang\affmark{3}\quad Kai~Chen\affmark{2,3,8,\dagmark}\quad Quan~Quan\affmark{1,2}\\[5pt]
  \fontsize{9}{11.5}\selectfont
  \affmark{1}Beihang University\qquad \affmark{2}Beijing Zhongguancun Academy\qquad \affmark{3}DeepCybo \\
  \affmark{4}University of Science and Technology of China\qquad \affmark{5}The Hong Kong University of Science and Technology (Guangzhou) \\
  \affmark{6}Huazhong University of Science and Technology\qquad \affmark{7}Harbin Institute of Technology \\
  \affmark{8}Zhongguancun Institute of Artificial Intelligence\\[2pt]
  \small This work was conducted at DeepCybo.\qquad
  \affmark{\dagmark}Corresponding author: \texttt{kaichen@zgci.ac.cn}
  \end{minipage}
}
\hypersetup{pdftitle={Identifying Embodiment Gaps as Context for Cross-Embodiment Robotic Policy Learning},
  pdfauthor={Zhaolong Shen, Chenyu Su, Xiaopeng LIN, Shijie Lian, Bin Yu, Haipeng Cao, Zishen Zhuang, Cong Huang, Kai Hu, Zhirui Zhang, Kai Chen, Quan Quan},
  bookmarksnumbered=true,bookmarksopen=false}

\IEEEoverridecommandlockouts
\IEEEaftertitletext{%
  \begingroup
  \normalfont\normalsize
  \noindent\begin{minipage}{\textwidth}
  \centering
  \includegraphics[width=.90\linewidth]{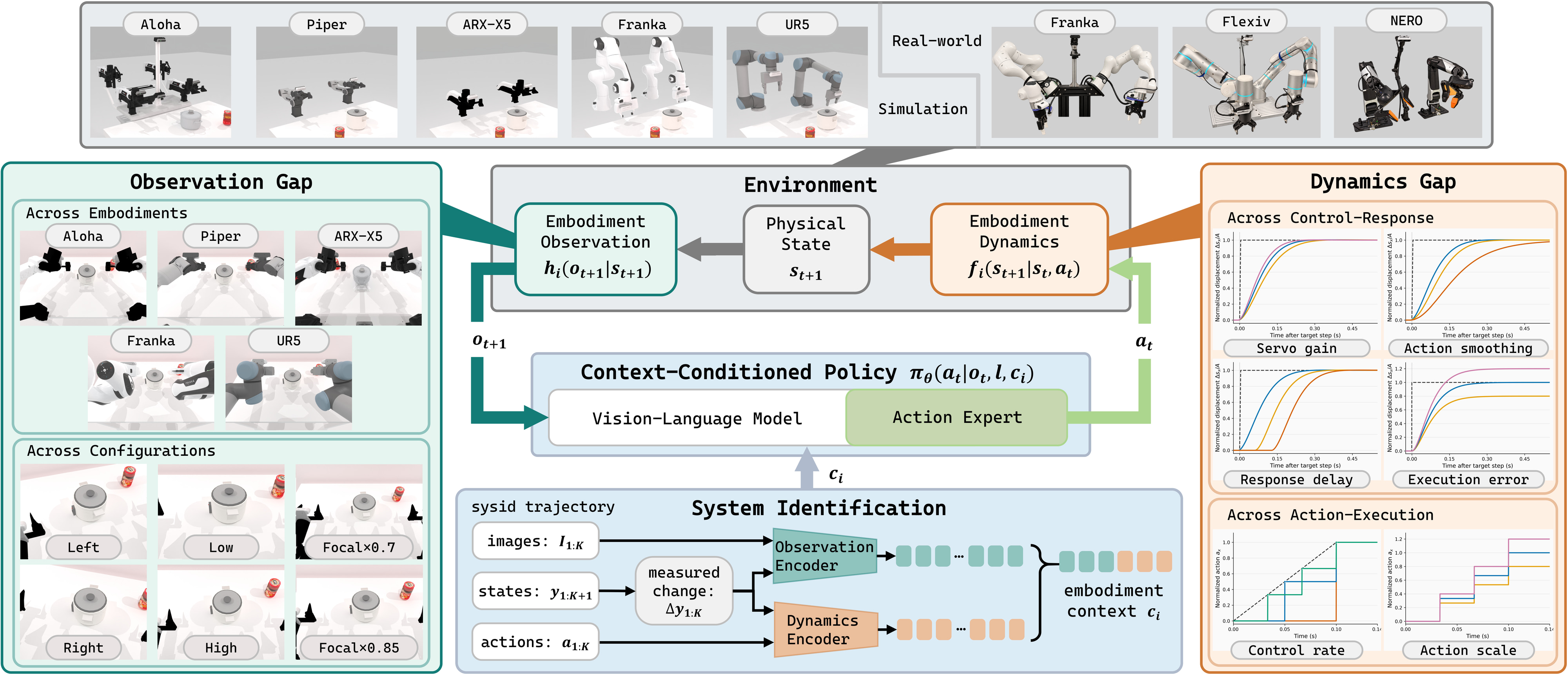}
  \captionof{figure}{
\textbf{Overview of cross-embodiment policy learning.} A policy interacts with the physical world through system dynamics and observation mappings (center), both of which vary across embodiments. These differences create dynamics (right) and observation (left) gaps that complicate learning and knowledge transfer. INSIDE extracts observation and dynamics contexts from measured interactions to condition the cross-embodiment policy.}
  \label{fig:teaser}
\end{minipage}
\par
  \endgroup
  \vspace{10pt}%
}

\begin{document}
\pagestyle{plain}
\raggedbottom
\pdfbookmark[0]{INSIDE}{paper}
\maketitle
\thispagestyle{plain}
\begin{abstract}
Demonstrations from diverse robots offer complementary task knowledge for learning cross-embodiment manipulation policies. However, this knowledge is entangled with embodiment-dependent observation and dynamics characteristics, hindering transfer across systems even under a unified action representation. We propose INSIDE (IN-context learning with System IDentification for Embodiment adaptation), a system-identification-inspired method that infers system information from robot interactions. Leveraging measured motion as a common reference, INSIDE encodes command--response and motion--image relationships into complementary dynamics and observation contexts. These contexts condition a shared generative policy, enabling action generation to account for system-specific observation and dynamics characteristics. We construct a cross-embodiment simulation benchmark spanning five robot embodiments with varied observation and dynamics configurations. INSIDE achieves 52.0\% mean success across three training seeds in the mixed-embodiment evaluation, compared with 40.0\% for the strongest evaluated baseline. Across three real-world bimanual platforms, it increases mean success from 42.6\% to 60.7\% over pooled training using the same demonstrations. Further experiments demonstrate transfer to unseen configurations and task--embodiment combinations, together with cross-task context reuse.
\end{abstract}

\section{Introduction}
\label{sec:introduction}

Learning manipulation policies from demonstrations across diverse robots
offers a promising approach to sharing task knowledge across platforms.
Large-scale cross-robot datasets demonstrate the benefits of heterogeneous
experience~\cite{oxe2023}, while Octo and OpenVLA learn transferable
manipulation behaviors through multi-robot pretraining~\cite{octo2024,openvla2024}.
More recently, $\pi_{0.5}$ combines multi-robot experience with broader
semantic supervision for task generalization~\cite{pi05_2025}. Yet reliable
zero-shot transfer to an entirely unseen embodiment remains difficult:
learned behaviors are intertwined with embodiment-dependent observation and dynamics characteristics, which vary across robots and are often modeled implicitly during policy learning.

Existing approaches address heterogeneity through shared architectures
or embodiment-specific prompts~\cite{crossformer2025,hpt2024,xvla2026},
transferable action representations~\cite{bar2026,lap2026}, and appearance
masking~\cite{cloak2026}. Interaction histories support system
adaptation~\cite{icwm2026}, motivating us to identify the relevant
system differences.
Polybot~\cite{polybot2023} observes that even a shared Cartesian interface
and inverse kinematics (IK) solver do not guarantee identical realized
motions. Robot mechanics and low-level control, including gains,
impedance, latency, and smoothing, introduce a \emph{dynamics gap} whose
effects can accumulate during action-chunk execution~\cite{act2023,diffusionpolicy2023}.
Meanwhile, morphology, camera geometry, and viewpoint create an
\emph{observation gap}: comparable physical states and motions can produce
different visual observations. The same task objective can
require different action requests across systems
(Appendix~\ref{app:system-context-theory}). This raises a fundamental question: \emph{Can we identify embodiment-related system information to facilitate policy learning and task-knowledge transfer across robots?}

Our insight is to represent embodiment characteristics as
\emph{interaction-derived context}, grounded in measured motion.
Inspired by system identification~\cite{ljung2010,uposi2017}, we connect
action requests, measured motion, and images:
command--response relationships describe how a system executes actions,
while motion--image relationships describe how its motion appears.
Direct command--image relationships mix execution and visual
differences. Learning reusable context requires separating system
properties from task-specific trajectories and integrating this
information into action generation.

We introduce \textbf{INSIDE} (\textbf{IN}-context learning with
\textbf{S}ystem \textbf{ID}entification for \textbf{E}mbodiment adaptation),
a method for context-conditioned cross-embodiment policy learning
(Fig.~\ref{fig:teaser}). A motion-guided observation encoder extracts
observation context, while a temporal dynamics encoder captures dynamics
context from action requests and measured motion. These contexts
condition a flow-based generative policy on system-specific observation and
dynamics characteristics. Cross-trajectory response prediction and
auxiliary configuration objectives encourage reusable system
representations across independent records. The encoders are jointly
trained with the shared policy through action learning, and we compare
conditioning interfaces to establish how the identified information can
guide action generation.

We extend RoboTwin~2.0~\cite{robotwin2025} with a unified bimanual Cartesian
interface and diverse observation and dynamics variations across five
embodiments. INSIDE achieves 52.0\% overall success versus 35.8\% for direct
data pooling and 40.0\% for the strongest baseline, with action-expert
cross-attention performing best. At matched total data budgets,
mixed-embodiment learning outperforms target-only training with one-fifth
as many target demonstrations. Further experiments demonstrate
configuration transfer and cross-task context reuse. On three physical
platforms, INSIDE outperforms baseline (60.7\% versus 42.6\% mean success)
and transfers to unseen task--embodiment combinations.
Our contributions are:
\begin{itemize}
    \item We propose \textbf{INSIDE}, a motion-grounded context-learning
    method that encodes complementary observation and dynamics contexts
    from robot interactions to facilitate cross-embodiment policy learning.
    \item We construct a \textbf{cross-embodiment benchmark} featuring five
    robotic embodiments, a unified bimanual action interface, and diverse
    observation and dynamics variations.
    \item We conduct a \textbf{systematic study} of how context
    integration and representation supervision affect heterogeneous-data
    utilization, cross-system transfer, and context reuse, with validation on three physical platforms.
\end{itemize}

\begin{figure*}[t]
\centering
\includegraphics[width=\textwidth]{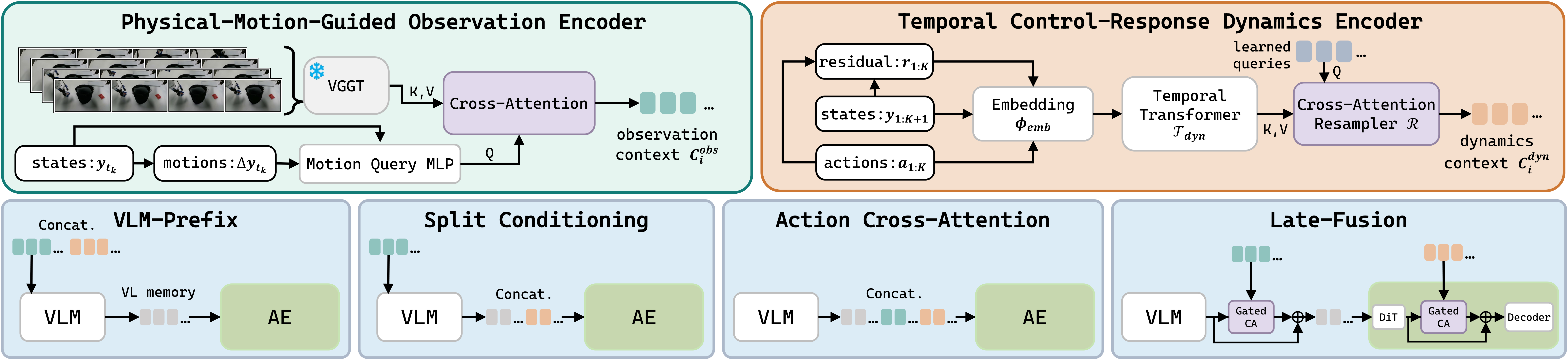}
\caption{\textbf{INSIDE architecture.} Top: from independent same-configuration records, measured motion queries frozen VGGT features to produce 15 observation tokens; a temporal dynamics encoder summarizes response residuals into eight dynamics tokens. Bottom: four alternative interfaces inject this context into the policy. VLM: vision--language model; AE: action expert; CA: cross-attention; DiT: diffusion Transformer; MLP: multilayer perceptron; Concat.: token concatenation.}
\label{fig:architecture}
\end{figure*}

\section{Related Work}
\label{sec:related}

\paragraph{Cross-Embodiment Policy Learning.}
Large-scale cross-robot datasets have enabled generalist
policies to learn manipulation behaviors across diverse
embodiments~\cite{oxe2023,octo2024,openvla2024,pi05_2025}.
To accommodate heterogeneous robots, prior work has
explored shared architectures with heterogeneous tokens
or embodiment-specific prompts~\cite{hpt2024,crossformer2025,xvla2026}.
Other approaches seek transferable action representations
through behavioral alignment or language~\cite{bar2026,lap2026},
shared latent actions across dexterous hands~\cite{crosshand2026},
embodiment appearance masking~\cite{cloak2026},
and robot-specific Cartesian adapters~\cite{space2026}.
Recent studies further examine how data composition,
action representations, and target-embodiment exposure
affect transfer~\cite{diversity2026,zeta2026}.
Related research also explores preserving semantic
capabilities~\cite{yu2026twinbrainvla},
strengthening language grounding~\cite{lian2026langforce},
and incorporating geometric features~\cite{yu20263d}.

\paragraph{General System Identification in Robotics.}
System identification characterizes system dynamics
from input--output measurements~\cite{ljung1999}.
For robotic adaptation, state--action histories have
been used to infer dynamics parameters or latent system
representations~\cite{uposi2017,rma2021}.
Learned visuomotor Jacobian fields further capture
relationships between robot motion and visual
changes~\cite{jacobianfields2025}.
Building on the role of physical interactions in
revealing system properties, INSIDE uses measured motion
to encode complementary command--response and
motion--image relationships.

\paragraph{In-Context Learning and Adaptation for Robotics.}
Context-based meta-reinforcement learning uses latent
task inference to adapt policy behavior~\cite{pearl2019}.
In robotic learning, in-context methods condition policies
on additional experience without updating model parameters
at inference.
This experience can take the form of trajectory prompts
or retrieved, temporally aligned demonstrations~
\cite{icrt2025,icivla2026,contextflow2026},
while recent visual histories can also provide
short-horizon intent information~\cite{lian2026intentvla}.
Beyond task-related context, interaction histories can
characterize system configurations and support policy
adaptation~\cite{icwm2026}.
INSIDE builds on this direction by grounding system
context in measured physical motion and jointly learning
its extraction and use in a shared generative policy
from heterogeneous robot demonstrations.

\section{Proposed Method}
\label{sec:method}

\subsection{Problem Setup}
\label{sec:problem}
We consider cross-embodiment policy learning across bimanual robotic
systems, where each system $i$ specifies a robot embodiment
together with its sensing and control configurations.
Its effective dynamics $f_i$ govern transitions of the robot--environment state $\mathbf{s}_t$, including controller memory, under action requests $\mathbf{a}_t$, while the observation mapping $h_i$ produces the available measurements:
\begin{equation}
    \mathbf{s}_{t+1}\sim f_i(\cdot\mid\mathbf{s}_t,\mathbf{a}_t),\qquad
    o_t\sim h_i(\cdot\mid\mathbf{s}_t),
    \label{eq:system-mappings}
\end{equation}
where the common observation $o_t=(\mathbf{I}_t,\mathbf{y}_t)$ comprises head- and wrist-camera RGB images and a 14-dimensional measured proprioceptive state $\mathbf{y}_t$ containing both end-effector poses and gripper widths (mm). All systems use a 14-dimensional action request $\mathbf{a}_t$: a world-frame translation increment, a rotation increment, and an absolute gripper-width target for each arm. Robot-specific IK and low-level controllers execute these requests.

For each supervised task example, we sample an interaction record $\mathcal S_i$ from a different demonstration under the same system configuration. A dual-branch encoder $E$ transforms this record into observation and dynamics contexts, which condition a shared action policy:
\begin{equation}
    \begin{aligned}
        c_i &= E(\mathcal S_i)=(\mathbf{C}_i^{\mathrm{obs}},\mathbf{C}_i^{\mathrm{dyn}}),\\
        \widehat{\mathbf{A}}_t &\sim \pi_{\boldsymbol\theta}(\cdot\mid o_t,\ell,c_i).
    \end{aligned}
    \label{eq:system-policy}
\end{equation}
Here $\ell$ is the task instruction,
$\mathbf A_t$ and $\widehat{\mathbf A}_t$
denote demonstrated and policy-generated action chunks, respectively.

\subsection{Motion-Grounded System Context}
\label{sec:motion-context}

Direct command--image relationships conflate how commands produce
motion with how that motion appears. We therefore use measured
end-effector motion as a common physical reference: command--response
histories characterize effective control behavior, while motion--image
relationships characterize system-specific observation. Two encoders extract
these complementary contexts from an interaction record
containing $K=128$ consecutive action--state transitions.
For the observation branch, we sample $F=16$ head-camera frames uniformly, about eight control steps apart, to
capture discernible visual changes (Fig.~\ref{fig:architecture}).

\paragraph{Motion-guided observation context.}
\label{sec:observation-context}
Camera geometry and robot appearance change how a physical motion
appears in images. We therefore use measured motion to query visual
features, grounding context extraction in a known physical change. A frozen Visual Geometry Grounded Transformer (VGGT)~\cite{vggt2025} jointly encodes the sampled frames. Its image encoder and geometric pretraining provide appearance cues with viewpoint information. For the $k$-th sampled frame at control step $t_k$, we spatially pool its patch features into 16 tokens, retain one camera token, and project all 17 tokens into $\mathbf{V}_k\in\mathbb R^{17\times256}$.
For adjacent sampled frames, $\Delta\mathbf{y}_k=\mathbf{y}_{t_{k+1}}\ominus\mathbf{y}_{t_k}$ measures motion between the two endpoints. We encode the initial state, this inter-frame motion, and temporal sampling information into a query $\mathbf{q}_k\in\mathbb R^{256}$ that reads the paired visual tokens:
\begin{equation}
    \begin{aligned}
        \mathbf{q}_k &= \operatorname{MLP}([\mathbf{y}_{t_k},\Delta\mathbf{y}_k,\rho_k,\delta_k]),\\
        \mathbf{c}_k^{\mathrm{obs}} &= \operatorname{CrossAttn}(\mathbf{q}_k,[\mathbf{V}_k;\mathbf{V}_{k+1}]).
    \end{aligned}
    \label{eq:observation-context}
\end{equation}
Here $\ominus$ computes translational and gripper differences and the relative rotation through the $\mathrm{SO}(3)$ logarithm; $\rho_k$ and $\delta_k$ describe the normalized frame position and sampling span. The motion query attends to geometric evidence from both frames, yielding one observation token per interval. Their concatenation gives $\mathbf{C}_i^{\mathrm{obs}}=[\mathbf{c}_1^{\mathrm{obs}};\ldots;\mathbf{c}_{F-1}^{\mathrm{obs}}]\in\mathbb R^{15\times256}$.

\paragraph{Temporal dynamics context.}
\label{sec:response-context}
The dynamics branch characterizes command--response relationships under the robot's low-level controller. For a measured state $\mathbf{y}_j$ and recorded request $\mathbf{a}_j$ before configuration-dependent scaling, delay, and smoothing, let $f_{\mathrm{nom}}(\mathbf{y}_j,\mathbf{a}_j)$ denote the next state under ideal command realization: the requested translation is applied, the rotation increment is left-composed, and the gripper reaches its target. The residual between this nominal state and the measured next state is
\begin{equation}
    \mathbf{r}_j=\mathbf{y}_{j+1}\ominus f_{\mathrm{nom}}(\mathbf{y}_j,\mathbf{a}_j).
    \label{eq:response-residual}
\end{equation}
Control gains affect response magnitude, while smoothing and delays
introduce temporal dependence. We therefore encode sequences of
response residuals to capture these complementary properties. A learned embedding $\phi_{\mathrm{emb}}$ combines $\mathbf{y}_j$, $\mathbf{a}_j$, $\mathbf{r}_j$, and recorded timing; a two-layer temporal Transformer $\mathcal T_{\mathrm{dyn}}$ models their dependencies. A resampler $\mathcal R$ summarizes the sequence with learned queries:
\begin{equation}
    \begin{aligned}
        \mathbf{z}_j &= \phi_{\mathrm{emb}}(\mathbf{y}_j,\mathbf{a}_j,\mathbf{r}_j,\Delta t_j,T_j),\\
        \mathbf{C}_i^{\mathrm{dyn}} &= \mathcal R\!\left(\mathcal T_{\mathrm{dyn}}(\mathbf{z}_{1:K})\right).
    \end{aligned}
    \label{eq:response-context}
\end{equation}
Here $\Delta t_j$ is the recorded transition interval and $T_j$ is its cumulative time coordinate. The resulting $\mathbf{C}_i^{\mathrm{dyn}}\in\mathbb R^{8\times256}$ captures temporal control-response characteristics.

\subsection{Context-Conditioning Interfaces}
\label{sec:context-conditioning}

Our cross-embodiment policy uses a Qwen3-VL-2B backbone~\cite{qwen2025} and a GR00T-style action expert~\cite{groot2025,pi0_2024}.
The VLM encodes the current images $\mathbf{I}_t$ and task instruction $\ell$; the action expert generates action chunks conditioned on these features, measured proprioception $\mathbf{y}_t$, and the flow state.
Both observation and dynamics characteristics affect the required action request,
suggesting that the action generator may benefit from accessing both
contexts. We study four natural interfaces to compare introducing context before
visual--language processing, during action generation, or at later
feature stages (Fig.~\ref{fig:architecture}):
\begin{itemize}
    \item \textbf{VLM-Prefix}: Both observation and dynamics tokens are projected and prepended to the VLM's multimodal input sequence~\cite{palme2023,xvla2026}.
    \item \textbf{Split Conditioning}: Observation tokens enter as a VLM prefix, while dynamics tokens are appended to the action expert's conditioning memory~\cite{pi0_2024,groot2025}.
    \item \textbf{Action Cross-Attention}: Both contexts are appended to the action expert's conditioning memory, allowing its cross-attention blocks to read observation and dynamics information during flow-velocity prediction~\cite{diffusionpolicy2023,groot2025}.
    \item \textbf{Late-Fusion}: Gated residual attention updates head-camera features after the VLM with observation context and action hidden states after the action Transformer with dynamics context~\cite{flamingo2022,vitadapter2023}.
\end{itemize}
All interfaces use the same encoder architectures, 15 observation tokens and eight dynamics tokens, task data, and learning objectives. Each variant is trained jointly with its own encoder weights.
In Sec.~\ref{sec:experiments}, we evaluate and compare the task performance of these four interfaces.

\begin{table*}[t]
\centering
\caption{\textbf{Conditioning-interface comparison.}
Success (\%) is mean $\pm$ sample standard deviation across three training seeds; Avg.\ is weighted by valid scene counts.
Std.: standard configuration; Obs.: observation variation; Dyn.: dynamics variation.
Cyan highlights Action Cross-Attention; bold marks the highest mean in each column.}
\label{tab:conditioning}
\fontsize{7}{8}\selectfont
\setlength{\tabcolsep}{2pt}
\renewcommand{\arraystretch}{1.05}
\setlength{\aboverulesep}{0.2ex}
\setlength{\belowrulesep}{0.2ex}
\renewcommand{\tabularxcolumn}[1]{m{#1}}
\edef\tableonewidth{\the\linewidth}
\begin{tabularx}{\linewidth}{@{}>{\raggedright\arraybackslash}m{0.08\linewidth}>{\raggedright\arraybackslash}m{0.24\linewidth}*{7}{>{\centering\arraybackslash}X}@{}}
\toprule
\tableheadspan{Type} & \tableheadspan{Method}
& \multicolumn{3}{c}{\tableheadcell{Can transfer}}
& \multicolumn{3}{c}{\tableheadcell{Bottle shaking}} & \tableheadspan{Avg.} \\
\cmidrule(lr){3-5}\cmidrule(lr){6-8}
& & \tableheadcell{Std.} & \tableheadcell{Obs.} & \tableheadcell{Dyn.}
& \tableheadcell{Std.} & \tableheadcell{Obs.} & \tableheadcell{Dyn.} & \\
\midrule
& Pooled & 38.7\,$\pm$\,10.7 & 28.3\,$\pm$\,2.3 & 27.3\,$\pm$\,2.9 & 68.9\,$\pm$\,10.2 & 55.6\,$\pm$\,12.7 & 56.4\,$\pm$\,8.3 & 35.8\,$\pm$\,3.8 \\
\raisebox{\dimexpr-0.5\height+0.3\baselineskip\relax}[0pt][0pt]{\shortstack[l]{Baselines}}
& Robot-ID & 39.7\,$\pm$\,5.9 & 27.8\,$\pm$\,4.2 & 27.5\,$\pm$\,1.8 & 80.0\,$\pm$\,6.7 & 55.6\,$\pm$\,8.7 & 65.5\,$\pm$\,7.3 & 37.3\,$\pm$\,1.2 \\
& Generic-History & 45.0\,$\pm$\,10.5 & 27.3\,$\pm$\,11.8 & 32.5\,$\pm$\,2.4 & \textbf{84.4}\,$\pm$\,10.2 & 58.3\,$\pm$\,7.2 & 64.2\,$\pm$\,11.8 & 40.0\,$\pm$\,6.9 \\
\midrule
& VLM-Prefix & 43.3\,$\pm$\,9.3 & 27.6\,$\pm$\,8.6 & 33.8\,$\pm$\,5.8 & 62.2\,$\pm$\,15.4 & 65.3\,$\pm$\,14.6 & 61.8\,$\pm$\,3.1 & 39.5\,$\pm$\,4.9 \\
\raisebox{\dimexpr-0.5\height-0.25\baselineskip\relax}[0pt][0pt]{\shortstack[l]{INSIDE}}
& Split Conditioning & 36.7\,$\pm$\,4.9 & 23.3\,$\pm$\,5.5 & 30.6\,$\pm$\,3.7 & 68.9\,$\pm$\,7.7 & 51.4\,$\pm$\,8.7 & 55.8\,$\pm$\,6.9 & 34.8\,$\pm$\,1.6 \\
& Late-Fusion & 38.3\,$\pm$\,9.3 & 25.9\,$\pm$\,4.5 & 31.2\,$\pm$\,5.7 & 66.7\,$\pm$\,6.7 & 56.9\,$\pm$\,2.4 & 60.6\,$\pm$\,9.2 & 36.8\,$\pm$\,3.9 \\
\rlap{\textcolor{cyan!14}{\rule[-2.4pt]{\tableonewidth}{8.4pt}}}%
& \textbf{Action Cross-Attention} & \textbf{50.3}\,$\pm$\,7.6 & \textbf{38.8}\,$\pm$\,12.5 & \textbf{49.1}\,$\pm$\,2.5 & 82.2\,$\pm$\,10.2 & \textbf{80.6}\,$\pm$\,2.4 & \textbf{76.4}\,$\pm$\,7.3 & \textbf{52.0}\,$\pm$\,6.3 \\[-2.5pt]
\bottomrule
\end{tabularx}
\end{table*}

\subsection{Training and Deployment}
\label{sec:training-objectives}

System context should remain useful beyond its source trajectory.
We jointly train the policy and context encoders with three objectives:
action learning for task execution, cross-trajectory response prediction
for reusable control information, and configuration supervision for
consistency across independent records of the same configuration.

\paragraph{Action learning.}
Following conditional flow matching~\cite{flow2022}, let $\mathbf{A}$ denote the normalized form of $\mathbf{A}_t$ and $\boldsymbol\epsilon\sim\mathcal N(\mathbf{0},\mathbf{I})$ denote Gaussian noise. For flow time $\tau\in[0,1]$, define $\mathbf{A}_\tau=(1-\tau)\boldsymbol\epsilon+\tau\mathbf{A}$. The action expert predicts the corresponding velocity and minimizes
\begin{equation}
    \mathcal L_{\mathrm{action}}=\mathbb E\!\left[\operatorname{MSE}\!\left(v_{\boldsymbol\theta}(\mathbf{A}_\tau,\tau\mid o_t,\ell,c_i),\mathbf{A}-\boldsymbol\epsilon\right)\right].
    \label{eq:action-loss}
\end{equation}
The loss averages over valid action coordinates and backpropagates through the shared policy, conditioning interface, and context encoders. VGGT remains frozen.

\paragraph{Cross-trajectory response prediction.}
To encourage dynamics context to capture response properties shared
across trajectories, a training-only decoder $D_{\boldsymbol{\psi}}$ with learnable parameters $\boldsymbol{\psi}$ predicts measured response residuals from a different demonstration under the same system configuration. Its query $\mathbf{q}_j^{\mathrm{qry}}$ contains the current measured state, eight recent issued actions, and timing features. Conditioned on the independently extracted dynamics context, its prediction and training loss are
\begin{equation}
    \begin{aligned}
        \widehat{\bar{\mathbf{r}}}_j^{\mathrm{qry}}
            &=D_{\boldsymbol{\psi}}(\mathbf{q}_j^{\mathrm{qry}},\mathbf{C}_i^{\mathrm{dyn}}),\\
        \mathcal L_{\mathrm{response}}
            &=\mathbb E\!\left[\operatorname{MSE}\!\left(\widehat{\bar{\mathbf{r}}}_j^{\mathrm{qry}},\bar{\mathbf{r}}_j^{\mathrm{qry}}\right)\right],
    \end{aligned}
    \label{eq:response-loss}
\end{equation}
where $\bar{\mathbf{r}}_j^{\mathrm{qry}}$ is the standardized query residual and $\widehat{\bar{\mathbf{r}}}_j^{\mathrm{qry}}$ its prediction in the same standardized space. This objective connects context learned from one interaction to response behavior in another.

\paragraph{Embodiment-aware supervision.}
Independent records of the same system configuration should yield consistent contexts. For each branch $g\in\{\mathrm{obs},\mathrm{dyn}\}$, we supervise context with labels combining embodiment identity and branch-specific observation or dynamics settings. Cross-entropy (CE) loss $\mathcal L_{\mathrm{CE}}^g$ trains a classifier to predict these labels from context tokens. Supervised contrastive (SupCon) loss $\mathcal L_{\mathrm{SupCon}}^g$~\cite{supcon2020} operates on L2-normalized contexts. Records with the same label serve as positives, while those with different labels serve as negatives. Together, these losses encourage contexts to distinguish system configurations. We combine these two auxiliary objectives with action and response learning:
\begin{equation}
    \begin{aligned}
        \mathcal L_{\mathrm{config}} &= \frac{1}{2}\sum_g\left(\mathcal L_{\mathrm{CE}}^g+0.1\mathcal L_{\mathrm{SupCon}}^g\right),\\
        \mathcal L &= \mathcal L_{\mathrm{action}}+\lambda_r\mathcal L_{\mathrm{response}}+\lambda_c\mathcal L_{\mathrm{config}}.
    \end{aligned}
    \label{eq:total-loss}
\end{equation}
The auxiliary weights $\lambda_r$ and $\lambda_c$ gradually increase to 0.01. Appendix~\ref{app:implementation} details encoders, training, and deployment.

\paragraph{Frozen deployment.}
At inference, one selected interaction window is encoded and its
context cached for all policy queries within a rollout.
All learned parameters remain fixed, while the policy receives
updated images and measured states throughout execution.

\section{Experiments and Analysis}
\label{sec:experiments}

In simulation and real-world experiments,
we study: \textbf{(RQ1)} How should system context enter the policy?
\textbf{(RQ2)} Does context improve cross-embodiment data utilization and scaling?
\textbf{(RQ3)} How well do policies transfer to unseen configurations,
task--embodiment pairs, and embodiments?
\textbf{(RQ4)} Does the inferred context capture reusable system information?

\subsection{Experimental Setup}
\label{sec:exp-setup}

\paragraph{Simulation benchmark.}
Our simulation benchmark extends RoboTwin 2.0~\cite{robotwin2025}, including five bimanual embodiments: UR5--WSG, ARX X5, Franka Panda, Piper, and ALOHA AgileX.
All robots use a common 14-dimensional Cartesian action
interface, executed through a shared numerical IK framework
with robot-specific kinematic models.
Observation variations change camera pose, viewpoint, field of view, robot-base placement, and inter-arm geometry;
and dynamics variations change action scaling, servo gain, delay, smoothing, and frequency (Appendix~\ref{app:benchmark}).

\paragraph{Baselines and implementation.}
All methods share a Qwen3-VL-2B backbone and a GR00T-style flow-based action expert.
\emph{Pooled} learns a shared policy from mixed-robot demonstrations without system context~\cite{oxe2023,octo2024}.
\emph{Robot-ID} adds a learned embedding to each embodiment--observation--dynamics configuration, serving as an identity condition inspired by~\cite{xvla2026}.
\emph{Generic-History} supplies historical interactions directly to the VLM, following the formulation of~\cite{icwm2026}.
We compare these baselines with the four INSIDE conditioning interfaces in Sec.~\ref{sec:context-conditioning}.
Simulation policy comparisons use 20k updates on 8 $\times$ NVIDIA A100 GPUs with a global batch size of 64 and three training seeds.
Policies predict 16 actions, execute 8 before replanning, and use 4 flow steps.
Group averages are weighted by valid rollout counts.
Appendix~\ref{app:complete-results} lists evaluation cells, counts, and statistical conventions.

\subsection{Context-Conditioning Interfaces (RQ1)}
\label{sec:rq-conditioning}

We compare the four conditioning interfaces in Sec.~\ref{sec:context-conditioning} on training set M1000.
M1000 contains 500 can-transfer and 500 bottle-shaking demonstrations, with 100 per task--embodiment pair across five embodiments. Each pair includes 20 standard, 40 observation-varying, and 40 dynamics-varying demonstrations.
Training context windows come from independent demonstrations under
the same system configuration within the training subset.
Each task--embodiment--configuration cell provides multiple windows,
with one selected and fixed per evaluation rollout.
Table~\ref{tab:conditioning} covers 27 task--embodiment--configuration cells and 492 valid scenes per seed.

Action Cross-Attention achieves 52.0\% success, surpassing
Robot-ID (37.3\%) and Generic-History (40.0\%), indicating benefits
beyond categorical configuration conditioning and generic interaction history.
It exceeds VLM-Prefix, the strongest alternative interface, by
12.5 percentage points (pp). Late-Fusion and Split Conditioning
reach 36.8\% and 34.8\%, respectively, close to Pooled's
35.8\%.
With encoder architectures and objectives matched across INSIDE
variants, these results favor joint context access during action
generation: observation geometry links visual evidence to physical
actions, while response dynamics shapes command execution. This
helps explain the benefit of supplying observation context directly
to action generation. We adopt Action Cross-Attention for all
subsequent INSIDE experiments.

\subsection{Data Utilization and Scaling (RQ2)}
\label{sec:rq-utilization}

\begin{table}[t]
\centering
\caption{\textbf{Target-robot data utilization.}
Values are three-seed mean success (\%) on the same 60 UR5 can-transfer scenes per seed.
(a) S: UR5-only; (b) M: five-embodiment mixtures; (c) Z/F: zero-/few-shot, using four source embodiments and zero/ten UR5 demonstrations.
Dataset numbers give total demonstrations.}
\label{tab:data-efficiency}
\fontsize{7}{8}\selectfont
\setlength{\tabcolsep}{2pt}
\renewcommand{\arraystretch}{1.05}
\setlength{\aboverulesep}{0.2ex}
\setlength{\belowrulesep}{0.2ex}
\renewcommand{\tabularxcolumn}[1]{m{#1}}
\newcommand{\tabletwodata}[1]{\shortstack{#1}}
\begin{tabularx}{\linewidth}{@{}>{\raggedright\arraybackslash}m{0.235\linewidth}*{2}{>{\centering\arraybackslash}X}>{\centering\arraybackslash}m{0.245\linewidth}>{\centering\arraybackslash}X@{}}
\toprule
\tableheadcell{Dataset}
& \tableheadcell{Pooled}
& \tableheadcell{Robot-ID}
& \tableheadcell{Generic-History}
& \tableheadcell{Ours} \\
\midrule
\multicolumn{5}{@{}l}{\textbf{(a) Single-embodiment (UR5)}} \\
\tabletwodata{S200} & \tabletwodata{11.1} & \tabletwodata{16.7} & \tabletwodata{\textbf{25.6}} & \tabletwodata{22.2} \\
\tabletwodata{S500} & \tabletwodata{16.7} & \tabletwodata{23.3} & \tabletwodata{26.1} & \tabletwodata{\textbf{28.9}} \\
\tabletwodata{S1000} & \tabletwodata{21.7} & \tabletwodata{23.9} & \tabletwodata{26.7} & \tabletwodata{\textbf{41.1}} \\
\midrule
\multicolumn{5}{@{}l}{\textbf{(b) Mixed-embodiment (all)}} \\
\tabletwodata{M500} & \tabletwodata{30.6} & \tabletwodata{25.6} & \tabletwodata{36.7} & \tabletwodata{\textbf{56.7}} \\
\tabletwodata{M1000} & \tabletwodata{43.3} & \tabletwodata{41.1} & \tabletwodata{51.7} & \tabletwodata{\textbf{63.9}} \\
\midrule
\multicolumn{5}{@{}l}{\textbf{(c) Zero-/few-shot (UR5)}} \\
\tabletwodata{Z800} & \tabletwodata{0.0} & \tabletwodata{0.0} & \tabletwodata{0.0} & \tabletwodata{0.0} \\
\tabletwodata{Z1600} & \tabletwodata{0.0} & \tabletwodata{0.0} & \tabletwodata{0.0} & \tabletwodata{0.0} \\
\tabletwodata{F810} & \tabletwodata{5.6} & \tabletwodata{4.4} & \tabletwodata{12.2} & \tabletwodata{\textbf{12.8}} \\
\tabletwodata{F1610} & \tabletwodata{12.2} & \tabletwodata{9.4} & \tabletwodata{20.0} & \tabletwodata{\textbf{23.9}} \\
\bottomrule
\end{tabularx}
\end{table}

\paragraph{Learning across embodiments and configurations.}
Under identical M1000 data and training settings, INSIDE
outperforms Pooled in all six task--configuration groups
(Table~\ref{tab:conditioning}), achieving the highest
overall success rate among all compared methods.
Relative to Pooled, INSIDE gains 21.8 pp on can transfer
under dynamics variations and 25.0 pp on bottle shaking
under observation variations. These improvements demonstrate
more effective use of heterogeneous demonstrations,
particularly across observation and dynamics variations.

\paragraph{Leveraging other embodiments for a target robot.}
Table~\ref{tab:data-efficiency}(a,b) compares UR5-only (S) and
mixed-embodiment (M) training. At matched total demonstration counts,
INSIDE improves from 28.9\% with S500 to 56.7\% with
M500, and from 41.1\% with S1000 to 63.9\% with M1000,
using one-fifth as many UR5 demonstrations. On M1000, INSIDE
also exceeds Pooled by 20.6 pp. Moreover,
M500 INSIDE outperforms every M1000 baseline.
System context makes source-robot task experience more useful
by exposing the observation and dynamics characteristics needed to
execute shared behaviors on the target robot.

\paragraph{Scaling data and diversity.}
In Table~\ref{tab:data-efficiency}(b,c), M500--M1000 doubles the demonstration count across the same
five embodiments and configurations, improving INSIDE from
56.7\% to 63.9\% (+7.2 pp).
Z800--Z1600 and F810--F1610 scale up both the amount and diversity
of source-embodiment experience, with UR5 budgets fixed at zero
and ten demonstrations, respectively.
With ten target demonstrations, INSIDE gains 11.1 pp from
the additional source experience; Sec.~\ref{sec:rq-transfer}
reports the corresponding transfer results.
Together, these results support scaling system-conditioned learning through broader cross-embodiment and cross-configuration experience, including gains without additional target demonstrations.

\subsection{Cross-System Policy Transfer (RQ3)}
\label{sec:rq-transfer}

\begin{figure*}[t]
\centering
\includegraphics[width=\linewidth]{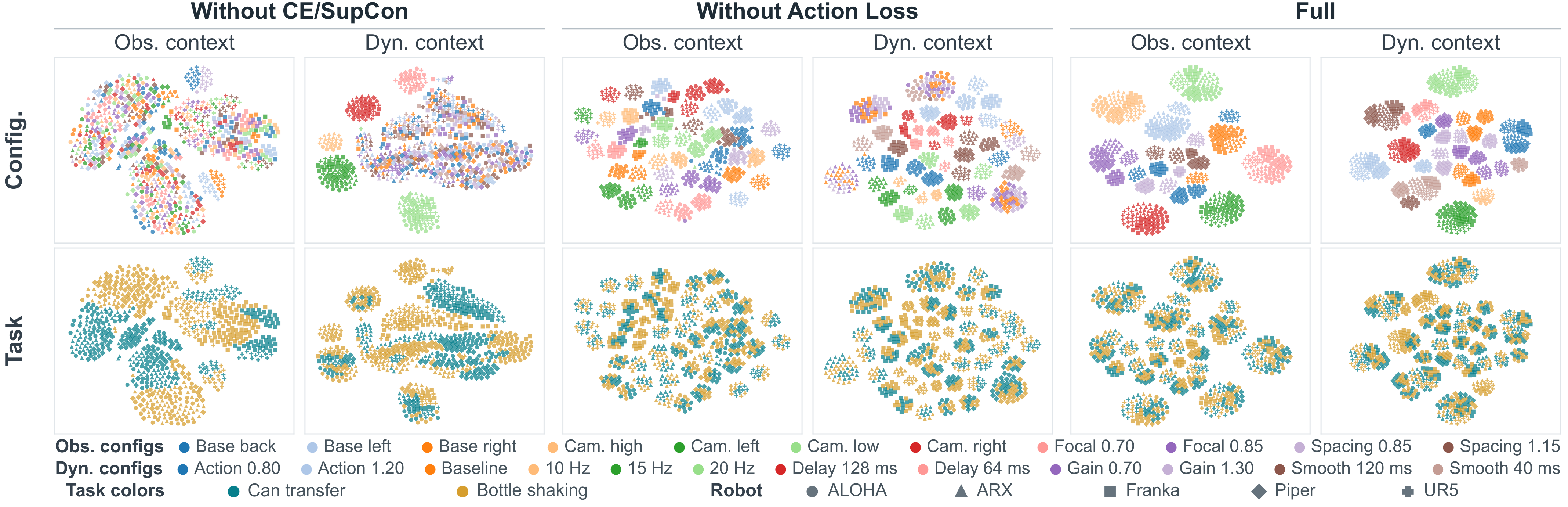}
\caption{\textbf{t-SNE visualization of system context.}
All variants retain response prediction; Full combines action, response, and configuration supervision.
They share 808 observation (Obs.) and 824 dynamics (Dyn.) records.
Each projection is recolored by configuration (top) and task (bottom); marker shapes denote embodiments.}
\label{fig:context-tsne}
\end{figure*}

\begin{table}[t]
\centering
\caption{\textbf{Frozen policy transfer.}
(a) Unseen observation (Obs.) and dynamics (Dyn.) configurations of known embodiments; (b) the held-out UR5 can-transfer pair under Pair900.
Values are three-seed mean success (\%) on matched scenes.
Comb.: unseen combinations of training factors; Extrap.: values beyond training ranges.}
\label{tab:frozen-transfer}
\fontsize{7}{8}\selectfont
\setlength{\tabcolsep}{3pt}
\renewcommand{\arraystretch}{1.05}
\setlength{\aboverulesep}{0.2ex}
\setlength{\belowrulesep}{0.2ex}
\renewcommand{\tabularxcolumn}[1]{m{#1}}
\begin{tabularx}{\linewidth}{@{}Ycccc@{}}
\toprule
\tableheadcell{Setting} & \tableheadcell{Pooled} & \tableheadcell{Robot-ID}
& \tableheadcell{Generic-History}
& \tableheadcell{Ours} \\
\midrule
\multicolumn{5}{@{}l}{\textbf{(a) Unseen config. of known embodiments}} \\
Obs. Comb. & \textbf{31.1} & 29.3 & 30.2 & \textbf{31.1} \\
Obs. Extrap. & 20.3 & 15.8 & 23.7 & \textbf{30.5} \\
Dyn. Comb. & 16.7 & 15.0 & 13.3 & \textbf{18.3} \\
Dyn. Extrap. & 5.9 & 5.1 & 5.1 & \textbf{18.1} \\
\midrule
\multicolumn{5}{@{}l}{\textbf{(b) Held-out task--embodiment pair}} \\
UR5--Can transfer & 3.4 & 0.0 & 0.0 & \textbf{7.5} \\
\bottomrule
\end{tabularx}
\end{table}

We evaluate transfer to unseen configurations, unseen task--embodiment
pairs, and new embodiments with zero or few target demonstrations.
Context-only transfer uses frozen models; few-shot conditions
incorporate a small target demonstration set into policy learning.
In Table~\ref{tab:frozen-transfer}, INSIDE obtains context from independent target-configuration records.
Appendix~\ref{app:transfer} details transfer protocols, evaluation configurations, and unseen-ID handling.

\paragraph{Unseen configurations.}
Table~\ref{tab:frozen-transfer}(a) tests unseen combinations of
training factors and values beyond their training ranges.
For unseen configurations, Robot-ID uses the nearest training-configuration embedding, whereas INSIDE infers context from interactions without requiring labels at inference.
The largest gains occur
under extrapolation: INSIDE achieves 30.5\% for observation
changes versus 23.7\% for the strongest baseline, and 18.1\%
for dynamics changes versus 5.9\% for Pooled.
The larger extrapolation gains suggest that interaction-derived
context can describe system changes not captured by the closest
training configuration. This is where identifying observation and
dynamics characteristics is most useful: the policy must adjust
execution beyond familiar system settings.

\paragraph{Unseen task--embodiment combinations.}
Training set Pair900 holds out UR5 can transfer, training on 800 demonstrations
from the four other embodiments and 100 UR5 bottle-shaking
demonstrations. The task and embodiment are individually observed.
With independent, matched-configuration UR5 context, frozen
INSIDE achieves 7.5\% success versus 3.4\% for Pooled
(Table~\ref{tab:frozen-transfer}(b)), indicating partial
transfer of task knowledge to a new robot--task pairing.
Sec.~\ref{sec:exp-real} evaluates the corresponding
real-world setting.

\paragraph{Zero- and few-shot embodiment transfer.}
We jointly train policies on source-embodiment demonstrations
with either zero or ten target-UR5 demonstrations.
Z800 and Z1600 use 800 and 1,600 demonstrations from the four
non-UR5 embodiments, respectively. All methods obtain 0.0\%
success on held-out UR5 in both settings
(Table~\ref{tab:data-efficiency}(c)). INSIDE reaches
12.8\% with F810 and 23.9\% with F1610, exceeding all baselines
at both source budgets. With ten target demonstrations fixed,
expanded source data and configuration coverage improve INSIDE
by 11.1 pp versus 7.8 pp for Generic-History, suggesting that
limited target experience makes additional cross-robot data usable.

\subsection{Context Reuse and Representation (RQ4)}
\label{sec:rq-context}

\begin{figure*}[t]
\centering
\includegraphics[width=\textwidth]{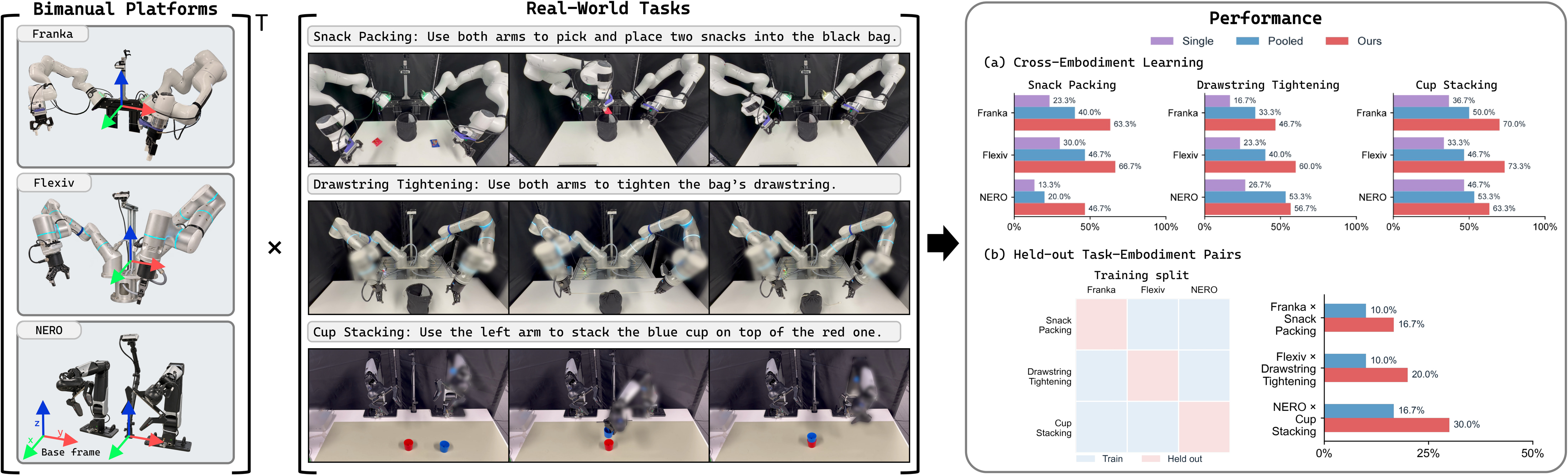}
\caption{\textbf{Real-world evaluation.} Left: three bimanual platforms and coordinate frames. Center: execution sequences for Snack Packing, Drawstring Tightening, and Cup Stacking. Right: (a) per-task cross-embodiment learning with Single, Pooled, and INSIDE; (b) the training split and frozen evaluation of three held-out task--embodiment pairs. Success rates use one training seed and 30 trials per method and pair.}
\label{fig:realworld}
\end{figure*}

\paragraph{Context reuse and mismatch.}
At fixed policy and scenes, context from another task under the same configuration yields 43.4\% success versus 45.8\% with matched history (Table~\ref{tab:mechanisms}(a)). Observation, dynamics, and joint mismatches using donors from the same embodiment reduce success to 27.7\%, 22.1\%, and 23.2\% (Appendix~\ref{app:context-analysis}).
These changes establish context use at inference, while the
smaller effect of changing tasks supports reusable observation
and dynamics information beyond the donor task.

\paragraph{Component and objective ablations.}
Table~\ref{tab:mechanisms}(b) uses matched initialization,
data, and training settings. Replacing motion-conditioned
queries with learned queries retains the frozen VGGT
features and token count, but reduces success from 45.8\%
to 37.4\%. This result supports grounding
observation context in measured motion rather than visual
features alone. Removing response prediction or CE/SupCon
reduces success to 33.0\% and 27.1\%. Response prediction
encourages context to explain a separate interaction, while
configuration supervision promotes consistency across independent
records. Together with the context-reuse results, these ablations
support learning system information that remains useful beyond
its source trajectory while contributing to task execution.

\begin{table}[t]
\centering
\caption{\textbf{Context interventions and retraining ablations.}
(a) Change context at fixed policy, physical system, scenes, and policy noise.
(b) Retrain with common initialization, data, and budgets.
Values are three-seed mean success (\%) on can transfer;
reference rows use the can-transfer subset of Table~\ref{tab:conditioning}.}
\label{tab:mechanisms}
\fontsize{7}{8}\selectfont
\setlength{\tabcolsep}{2pt}
\renewcommand{\arraystretch}{1.05}
\setlength{\aboverulesep}{0.2ex}
\setlength{\belowrulesep}{0.2ex}
\renewcommand{\tabularxcolumn}[1]{m{#1}}
\begin{tabularx}{\linewidth}{@{}Y*{4}{>{\centering\arraybackslash}m{0.10\linewidth}}@{}}
\toprule
\tableheadcell{} & \tableheadcell{Std.} & \tableheadcell{Obs.}
& \tableheadcell{Dyn.} & \tableheadcell{Avg.} \\
\midrule
\multicolumn{5}{@{}l}{\textbf{(a) Context interventions}} \\
Matched history & 50.3 & 38.8 & 49.1 & 45.8 \\
Different task & 46.7 & 37.4 & 46.5 & 43.4 \\
Obs. mismatch & 25.3 & 22.3 & 34.0 & 27.7 \\
Dyn. mismatch & 22.0 & 24.5 & 20.1 & 22.1 \\
Joint mismatch & 20.3 & 23.0 & 25.2 & 23.2 \\
\midrule
\multicolumn{5}{@{}l}{\textbf{(b) Retraining ablations}} \\
Full objective & 50.3 & 38.8 & 49.1 & 45.8 \\
w/o motion guidance & 42.7 & 32.4 & 38.4 & 37.4 \\
w/o response prediction & 40.3 & 23.0 & 37.1 & 33.0 \\
w/o CE/SupCon & 32.0 & 23.7 & 27.0 & 27.1 \\
\bottomrule
\end{tabularx}
\end{table}

\paragraph{Context visualization.}
Figure~\ref{fig:context-tsne} compares \emph{Without CE/SupCon},
\emph{Without Action Loss}, and \emph{Full}
supervision, with all variants trained for 40k updates
on the expanded two-task dataset spanning five embodiments
and all collected configurations. The encoder architectures and
initialization are identical across variants, and all retain
response prediction. Full combines action, response, and
configuration supervision. It produces clearer configuration
grouping than training without CE/SupCon,
while recoloring the same projections by task reveals
overlap within several groups. This organization connects
the representation study to the behavioral interventions:
different task records can preserve useful system
information, whereas context from the wrong configuration
changes the resulting control behavior.

\subsection{Real-World Experiments}
\label{sec:exp-real}

We evaluate our method on Franka Research~3, Flexiv Rizon~4s, and
AgileX NERO bimanual platforms (details in Table~\ref{tab:realworld-platforms}).
The tasks are \emph{Snack Packing}, \emph{Drawstring Tightening}, and \emph{Cup Stacking} (Fig.~\ref{fig:realworld}).
Observation and state/action representations follow simulation. Cartesian poses and actions use a right-handed, $z$-up world frame centered between the arm-base origins.
Training follows the simulation hardware and settings; inference uses a single RTX 4090.
Each task--embodiment pair uses 30 evaluation trials (Appendix~\ref{app:realworld}).
\begin{table}[t]
\centering
\caption{\textbf{Real-world platform configurations.}
Each platform provides one head/workspace view and two wrist views using Intel RealSense cameras.}
\label{tab:realworld-platforms}
\fontsize{7}{8}\selectfont
\setlength{\tabcolsep}{2pt}
\renewcommand{\arraystretch}{1.05}
\setlength{\aboverulesep}{0.2ex}
\setlength{\belowrulesep}{0.2ex}
\renewcommand{\tabularxcolumn}[1]{m{#1}}
\begin{tabularx}{\linewidth}{@{}>{\raggedright\arraybackslash}m{0.25\linewidth}>{\centering\arraybackslash}m{0.20\linewidth}>{\centering\arraybackslash}X>{\centering\arraybackslash}m{0.18\linewidth}@{}}
\toprule
\tableheadcell{Platform} & \tableheadcell{Gripper}
& \tableheadcell{RGB-D cameras} & \tableheadcell{Control mode} \\
\midrule
Franka Research 3 & Robotiq 2F-85 & $3\times$ D435i & Impedance \\
Flexiv Rizon 4s & GRAV & $3\times$ D435i & Position \\
AgileX NERO & PIKA & $1\times$ D435i $+\,2\times$ D405 & Position \\
\bottomrule
\end{tabularx}
\end{table}

\paragraph{Cross-embodiment data utilization.}
For each task, Pooled and INSIDE train on the
same 150 demonstrations, with 50 from each platform, while Single
uses 50 demonstrations from each task--embodiment pair. INSIDE outperforms both baselines on all nine pairs (Fig.~\ref{fig:realworld}(a)), achieving
60.7\% mean success versus 42.6\% for Pooled and 27.8\%
for Single.
Pooled benefits from cross-platform task sharing, while INSIDE's
further 18.1 pp gain on the same data highlights the value of
accounting for observation and dynamics differences. Together
with the controlled simulation ablations, this supports our central
insight: shared task knowledge becomes more useful when action
generation also receives information about how the executing
system observes and responds.

\paragraph{Unseen task--embodiment combinations.}
We hold out the three diagonal pairs of the $3\times3$
task--embodiment matrix (shown in Fig.~\ref{fig:realworld}(b)) and jointly train Pooled and
INSIDE on the remaining six pairs using 300 demonstrations (50 per pair).
Each task and platform appears in two training pairs. INSIDE obtains context from
independent records of the target platform's observed
tasks. With all parameters fixed, INSIDE achieves 22.2\% mean success
versus 12.2\% for Pooled, with gains on all three held-out
pairs.
This suggests that system context inferred from one
task can be reused with task knowledge acquired on
other platforms, extending RQ4's controlled context
interventions to execution on unseen task--embodiment
combinations.

\section{Conclusion}
\label{sec:conclusion}

INSIDE learns motion-grounded observation and dynamics contexts to adapt
cross-embodiment generative policies to embodiment-specific observation
and dynamics characteristics. Experiments demonstrate improved
heterogeneous-data utilization and skill transfer across configurations
and task--embodiment combinations, with validation on three physical
platforms. Zero-shot transfer to entirely unseen embodiments remains
challenging, motivating representations that better disentangle
transferable task knowledge from embodiment-specific characteristics.
Scaling context learning across more robots, observation
configurations, and control responses may enable frozen policies to
adapt to unseen embodiments using short interaction records.

\FloatBarrier
\section*{Acknowledgments}
We used ChatGPT to help organize and edit the manuscript,
OpenAI Codex to assist with parts of the implementation,
and both tools to edit the \LaTeX{} source.
\IEEEtriggeratref{33}
\bibliographystyle{IEEEtran}
\bibliography{reference}

\clearpage
\appendices
\renewcommand{\theHfigure}{supp.\arabic{figure}}
\renewcommand{\theHtable}{supp.\arabic{table}}
\renewcommand{\theHequation}{supp.\Alph{section}.\arabic{equation}}
\onecolumn
\pdfbookmark[0]{Supplementary Material}{supplement}
\begin{center}
  {\Large\bfseries \thetitle\par}
  \vspace{0.5em}
  {\large Supplementary Material\par}
\end{center}
\vspace{1em}
\numberwithin{equation}{section}
\setcounter{figure}{0}
\setcounter{table}{0}
\renewcommand{\thefigure}{S\arabic{figure}}
\renewcommand{\thetable}{S\arabic{table}}
\section{Theoretical Analysis}\label{app:theory}
\label{app:system-context-theory}

We analyze why a shared action interface and transferable task knowledge
can leave system-dependent uncertainty in action selection. A local
command--response model connects three aspects of cross-embodiment
learning: changes in closed-loop behavior, ambiguity in pooled task
experience, and the value of interaction-derived context. The analysis
focuses on one translational component of the Cartesian interface,
with identical sensing and task conditions, to isolate the dynamics gap.
As in Sec.~\ref{sec:problem}, $i$ indexes a system configuration
that includes the robot and its controller.

\subsection{Shared Commands and System-Dependent Responses}
\label{app:effective-response}

Consider the measured end-effector position $p_t$ along one axis and
its requested displacement $a_t$. Over one control interval, let
\begin{equation}
    p_{t+1}=p_t+b_i a_t,\qquad b_i>0.
    \label{eq:app-response-model}
\end{equation}
The coefficient $b_i$ represents the effective response of system $i$,
including the robot and its low-level controller. It measures realized
motion per unit request in the shared command coordinates.
We assume the commands considered below are feasible and that this
local response remains constant over the analyzed motion.

For a target position $p^\star$, define $e_t=p^\star-p_t$.
A fixed feedback policy with gain $\kappa$, $a_t=\kappa e_t$, gives
\begin{equation}
    e_{t+1}=(1-b_i\kappa)e_t.
    \label{eq:app-fixed-feedback}
\end{equation}
Thus, convergence requires $0<b_i\kappa<2$. A gain that is stable on a
source system need not remain stable after the effective response
changes. For example, $\kappa=1$ yields one-step convergence when $b_i=1$
but divergent oscillations when $b_i=2.2$. Conversely, response changes
that preserve $0<b_i\kappa<2$ can be absorbed by feedback, although they
change the convergence rate. Shared command semantics alone therefore
do not determine the behavior of the policy--system closed loop.

\subsection{Irreducible Ambiguity Without System Information}
\label{app:information-limit}

Now consider two systems with $b_1\ne b_2$ that present the same current
policy input $(o_t,\ell)$, including measured proprioception, and require
the same nonzero displacement $d$ over the next control interval.
Conditioned on this input, suppose the two systems are equally likely.
A policy without additional system information must use the same
conditional action distribution on both systems. Its physical execution
risk is
\begin{equation}
    \mathcal R(\pi)=\frac{1}{2}\mathbb E_{a\sim\pi}
    \left[(b_1a-d)^2+(b_2a-d)^2\right].
    \label{eq:app-execution-risk}
\end{equation}
This objective measures squared error in realized displacement.
The expectation is over policy randomization at the shared current input.

\begin{prop}[An information-limited execution error]
\label{prop:app-ambiguity}
For any deterministic or randomized policy whose action depends only
on the shared current input,
\begin{equation}
    \mathcal R(\pi)\ge
    \frac{d^2(b_1-b_2)^2}{2(b_1^2+b_2^2)}>0.
    \label{eq:app-risk-lower-bound}
\end{equation}
The bound is attained by the deterministic command
$a^\star=d(b_1+b_2)/(b_1^2+b_2^2)$.
\end{prop}

\begin{proof}
Let $\mu$ and $\sigma^2$ be the mean and variance of the policy's action.
Completing the square gives
\begin{equation}
\begin{aligned}
    \mathcal R(\pi)
    ={}&\frac{b_1^2+b_2^2}{2}
        \left[(\mu-a^\star)^2+\sigma^2\right]\\
      &+\frac{d^2(b_1-b_2)^2}{2(b_1^2+b_2^2)}.
\end{aligned}
\label{eq:app-risk-decomposition}
\end{equation}
The first term is nonnegative and vanishes when $a=a^\star$ almost surely.
Policies with infinite second moment have infinite risk and also
satisfy the bound.
\end{proof}

The same target displacement $d$ requires commands $d/b_1$ and
$d/b_2$ on the two systems. With identical policy inputs, the lower
bound depends on $d$, $b_1$, and $b_2$. Action randomization contributes
the nonnegative variance term in Eq.~\eqref{eq:app-risk-decomposition}.

A task-tolerance interpretation follows from the minimax error:
\begin{equation}
    \min_a\max_{i\in\{1,2\}}|b_i a-d|
    =|d|\frac{|b_1-b_2|}{b_1+b_2}.
    \label{eq:app-minimax-error}
\end{equation}
Indeed, writing $r_i=b_i a-d$ gives
$b_2r_1-b_1r_2=(b_1-b_2)d$; the triangle inequality yields the
lower bound, attained by $a=2d/(b_1+b_2)$.
If the allowed error is smaller than this value, no single command
can satisfy both systems over the specified interval. Meeting that
precision requirement therefore requires distinguishing the two systems.

\subsection{Interaction Context and Frozen Execution}
\label{app:context-control}

Independent interactions supply information absent from the current
image and proprioception. Under Eq.~\eqref{eq:app-response-model},
a calibration sequence obeys
$\Delta p_j=b_i a_j+\nu_j$, where $\nu_j$ is calibration measurement
noise. An illustrative context estimate is
\begin{equation}
    \widehat b_i=
    \frac{\sum_{j=1}^{K}a_j\Delta p_j}
         {\sum_{j=1}^{K}a_j^2},
    \qquad \sum_{j=1}^{K}a_j^2>0.
    \label{eq:app-response-estimate}
\end{equation}
Without noise, any such excitation recovers $b_i$. With noise,
$\widehat b_i-b_i=\sum_j a_j\nu_j/\sum_j a_j^2$.
The estimator uses the recorded requests and measured displacements
in the calibration sequence.

\begin{prop}[Context accuracy and control performance]
\label{prop:app-context-bound}
Suppose a context provides an estimate satisfying
$\widehat b_i\ge b_{\min}>0$ and
$|\widehat b_i-b_i|\le\epsilon_b$.
The fixed context-conditioned action rule $a=d/\widehat b_i$ satisfies
\begin{equation}
    |b_i a-d|\le |d|\frac{\epsilon_b}{b_{\min}}.
    \label{eq:app-context-error}
\end{equation}
For repeated position control with
$a_t=(p^\star-p_t)/\widehat b_i$, if
$\rho=\epsilon_b/b_{\min}<1$, then
\begin{equation}
    |e_t|\le\rho^t|e_0|.
    \label{eq:app-context-contraction}
\end{equation}
\end{prop}

\begin{proof}
Substitution gives
$b_i a-d=d(b_i-\widehat b_i)/\widehat b_i$, proving
Eq.~\eqref{eq:app-context-error}. The feedback rule similarly yields
$e_{t+1}=(1-b_i/\widehat b_i)e_t$, whose magnitude is at most
$\rho|e_t|$. Iterating establishes
Eq.~\eqref{eq:app-context-contraction}.
\end{proof}

Exact response context resolves the ambiguity in
Proposition~\ref{prop:app-ambiguity}. With approximate context,
the execution error depends on the estimation accuracy. A fixed
conditional rule can adjust its commands using the context of each
system, illustrating history-conditioned adaptation~\cite{uposi2017,rma2021}.

\subsection{Implications for Motion-Grounded Context Learning}
\label{app:motion-grounding}

Measured motion provides a shared reference for identifying
command--response and motion--image relationships. In a local vector
model,
\begin{equation}
    \Delta\mathbf{p}\simeq\mathbf{B}_i\mathbf{a}^{\mathrm p},\qquad
    \Delta\mathbf{v}\simeq\mathbf{J}_i\Delta\mathbf{p},
    \label{eq:app-motion-reference}
\end{equation}
where $\mathbf{a}^{\mathrm p},\Delta\mathbf{p}\in\mathbb R^3$ are the translational
request and measured response, and $\mathbf{B}_i\in\mathbb R^{3\times3}$
is the effective response matrix. The local Jacobian
$\mathbf{J}_i\in\mathbb R^{d_v\times3}$ maps physical motion to
image-feature displacement $\Delta\mathbf{v}\in\mathbb R^{d_v}$,
where $d_v$ is the feature dimension. Command--image pairs reveal the
composition $\mathbf{J}_i\mathbf{B}_i$;
measured motion provides separate evidence for command--response and
motion--image relationships. This motivates INSIDE's two
motion-grounded context branches and their use by a shared policy.

The local model shows how interaction-derived context can distinguish
systems with identical current inputs and different response coefficients.
The experiments evaluate the learned contexts through closed-loop
manipulation, context reuse, and transfer to unseen systems.

\section{Benchmark and Data}\label{app:benchmark}
\label{sec:benchmark}

\paragraph{Tasks and embodiments.}
We build on RoboTwin with five dual-arm embodiments: ALOHA AgileX, ARX X5, Franka Panda, Piper, and UR5 with WSG grippers. The platform combines a shared Cartesian interface with configurable sensing, robot placement, and control response. Its collection pipeline generates demonstrations for supported task--embodiment configurations and can be reused to expand individual experimental subsets. Controlled observation and dynamics variations use can transfer and bottle shaking.

Figure~\ref{fig:benchmark-task-embodiment} illustrates task--embodiment coverage with representative demonstrations. Can transfer and bottle shaking are represented on all five embodiments. Table~\ref{tab:training-allocations} specifies the training subsets used by the reported experiments.

\FloatBarrier
\noindent\begin{minipage}{\linewidth}
    \centering
    \captionsetup{hypcap=false}
    \renewcommand*{\theHfigure}{benchmark.\arabic{figure}}
    \includegraphics[width=.94\linewidth]{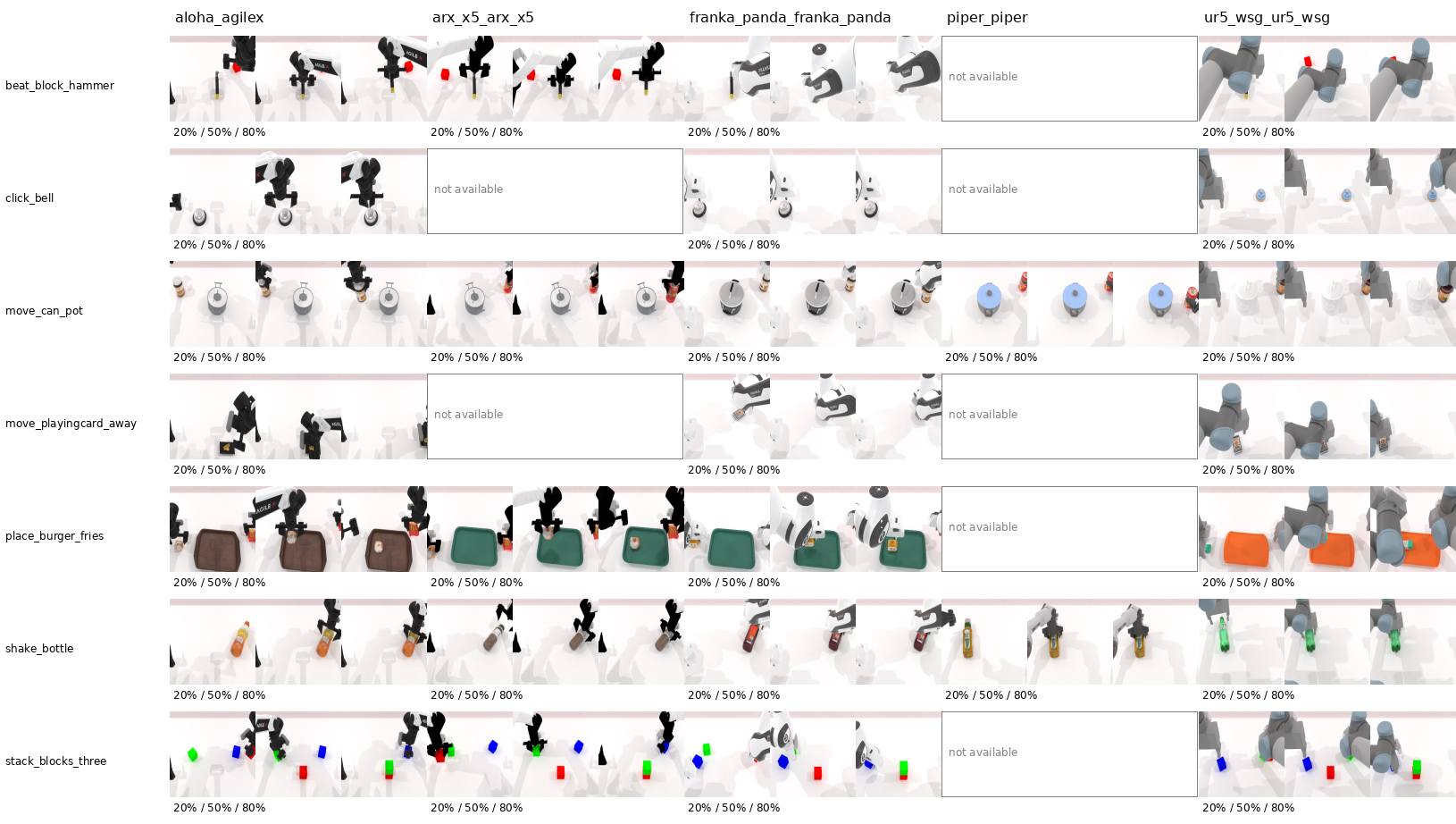}
    \captionof{figure}{\textbf{Task--embodiment coverage in simulation.}
    Rows denote tasks and columns denote robot embodiments.
    Each populated cell shows three head-camera frames from one demonstration, sampled at 20\%, 50\%, and 80\% of the trajectory.
    Cells marked \textit{not available} indicate combinations without demonstration examples in this collection.
    Table~\ref{tab:training-allocations} gives the experimental training allocations.}
    \label{fig:benchmark-task-embodiment}
\end{minipage}\par

\paragraph{Unified observations and actions.}
Every policy receives synchronized head, right-wrist, and left-wrist RGB images ($224\!\times\!224$), a task-specific language instruction, and a 14D measured state. For each arm, the state contains absolute world-frame position, orientation as a rotation vector, and current gripper width; the left arm precedes the right. Each 14D action contains a Cartesian translation increment, a world-frame rotation increment, and an absolute next gripper-width target per arm. Translations use metres and rotations use radians. Measured and target gripper widths use a common millimetre (mm) convention across embodiments. This interface accommodates both six- and seven-joint arms. A chunk consists of successive per-step increments, each applied relative to the live pose at execution.

\paragraph{Corrective labels and execution.}
We replay expert pose targets through the Cartesian controller and record the resulting live observations. For arm $b\in\{\mathrm L,\mathrm R\}$, let $\mathbf{p}_t^b$ and $\mathbf{R}_t^b$ be the measured end-effector position and orientation at policy step $t$, and let the superscript $*$ denote the expert target. The requested translation and rotation are
\begin{equation}
\begin{aligned}
    \mathbf{a}_t^{\mathrm p,b}&=\mathbf{p}_{t+1}^{*,b}-\mathbf{p}_t^b,\\
    \Delta\boldsymbol{\omega}_t^b&=\operatorname{Log}\!\bigl(\mathbf{R}_{t+1}^{*,b}(\mathbf{R}_t^b)^\top\bigr),
\end{aligned}
\label{eq:benchmark-corrective}
\end{equation}
together with the expert gripper target. After configuration-dependent command processing, the servo forms targets $\mathbf{p}_t^b+\widetilde{\mathbf{a}}_t^{\mathrm p,b}$ and $\operatorname{Exp}(\widetilde{\Delta\boldsymbol{\omega}}_t^b)\mathbf{R}_t^b$, where a tilde denotes the processed controller input. It interpolates motion over physics substeps, solves robot-specific IK, and applies joint-drive targets with motion limits. Thus, measured response remains dependent on the robot and controller. When available, post-processing controller inputs are stored separately from the pre-processing requests.

\paragraph{Controlled system variations.}
Starting from 30~Hz control and 240~Hz physics, single-factor dynamics variants change control frequency to 10/15/20~Hz, action scale to 0.8/1.2, drive gain to 0.7/1.3, delay to 64/128~ms, or smoothing time constant to 40/120~ms. Frequency changes alter physics steps per command. Gain scales stiffness by $\gamma$ and damping by $\sqrt{\gamma}$; delay uses a command queue, and smoothing uses $\alpha=1-\exp(-\Delta t_{\mathrm{ctrl}}/\tau_{\mathrm{smooth}})$, where $\Delta t_{\mathrm{ctrl}}$ is the controller interval and $\tau_{\mathrm{smooth}}$ the smoothing time constant. Delay is quantized to control steps. Requested and resolved settings are retained, and stored task timestamps follow a nominal sampling grid.

Observation and geometric variants comprise four head-camera positions aimed at the workspace, focal-length scales 0.70/0.85, three base translations of 8~cm with heading adjustment, and arm-spacing scales 0.85/1.15 for modular platforms. Base and spacing changes affect workspace geometry as well as appearance while retaining world-frame coordinates. Each experimental subset selects supported configurations from these variants.

\paragraph{Replay validation.}
We validate demonstration executability by resetting the original scene seed and controller configuration, sampling stored trajectories without replacement, and replaying controller inputs through the same servo. Stored post-processing inputs bypass command processing to avoid applying it twice. The collection gate requires at least 8/10 successes. Collection-time dynamics replay achieved 1,025/1,030 successes (99.5\%); the spatial supplement achieved 1,010/1,010. A separate 30~Hz diagnostic applied baseline requests through changed dynamics: same-configuration replay achieved 10/10, versus 48/70 (68.6\%) across altered configurations, with one unstable initialization excluded. These rates measure demonstration executability and sensitivity to system changes.

\subsection{Full Problem Formulation}
\label{app:full-formulation}

\subsubsection{Cross-Embodiment Robotic Systems}

We characterize a general robotic system $e_i$, including its embodiment and sensing and control configurations, by two mappings $e_i=(f_i,h_i)$. The dynamics $f_i$ describes the state transitions induced by policy commands, incorporating robot mechanics and low-level control, while $h_i$ maps the underlying physical state to policy observations:
\begin{equation}
    \mathbf{s}_{t+1}\sim f_i(\cdot\mid \mathbf{s}_t,\mathbf{a}_t),\qquad
    o_t\sim h_i(\cdot\mid \mathbf{s}_t).
    \label{eq:system}
\end{equation}
Here $i$ indexes system configurations and $t$ indexes policy control steps.
The variables $\mathbf{s}_t$, $o_t$, and $\mathbf{a}_t$ denote the underlying
physical state, policy observation, and action request, respectively.
Measured proprioception is a component of the policy observation $o_t$.

For bimanual manipulation, we adopt a shared observation and action interface across embodiments. The observation is $o_t=(\mathbf{I}_t,\mathbf{y}_t)$, where $\mathbf{I}_t$ comprises three camera views and $\mathbf{y}_t\in\mathbb R^{14}$ contains the two end-effector poses and gripper widths. For each arm $b\in\{\mathrm L,\mathrm R\}$ (left/right), we use relative Cartesian motion commands and an absolute gripper-width target:
\begin{equation}
    \begin{aligned}
        \mathbf{a}_t&=[\mathbf{a}_t^{\mathrm L},\mathbf{a}_t^{\mathrm R}]\in\mathbb R^{14},\\
        \mathbf{a}_t^b&=[\mathbf{a}_t^{\mathrm p,b},\Delta\boldsymbol{\omega}_t^b,g_t^{b,\mathrm{tar}}].
    \end{aligned}
    \label{eq:interface}
\end{equation}
Here $\mathbf{a}_t^{\mathrm p,b}$ and $\Delta\boldsymbol{\omega}_t^b$ denote the requested three-dimensional translation and rotation increments, and $g_t^{b,\mathrm{tar}}$ the absolute target gripper width in mm.
Motion increments are expressed in the world frame, with rotations left-composed with the current orientation. Robot-specific IK and low-level controllers execute these commands on both 6- and 7-DoF manipulators.

\subsubsection{Learning from Cross-Embodiment Data}

Suppose demonstrations are collected from $N$ robotic systems, where each system may represent a different embodiment or configuration. Let $\mathcal D_i$ denote the task demonstrations collected from system $e_i$. The pooled cross-embodiment dataset is
\begin{equation}
    \mathcal D=\bigcup_{i=1}^{N}\mathcal D_i,
    \qquad
    \mathcal D_i=\{\xi_{i,n}\}_{n=1}^{M_i},
    \label{eq:source-data}
\end{equation}
where $\xi_{i,n}$ denotes the $n$-th demonstration trajectory from system $e_i$, and $M_i$ is its trajectory count. Each training sample $d_t$ comprises the current observation $o_t$, task instruction $\ell$, and a demonstrated action chunk $\mathbf{A}_t$ of horizon $H$ ($H=16$ in the current policy):
\begin{equation}
    d_t=(o_t,\ell,\mathbf{A}_t),\qquad
    \mathbf{A}_t=(\mathbf{a}_t,\ldots,\mathbf{a}_{t+H-1}).
    \label{eq:training-sample}
\end{equation}

To account for system-dependent characteristics, we augment each training sample with a \emph{system context} $c_i=E(\mathcal S_i)$, where $\mathcal S_i$ is an independent interaction record under the same system configuration and $E$ denotes the context encoders. Different records can give different context estimates for the same system. The resulting samples condition a single shared policy:
\begin{equation}
    \begin{aligned}
        d_t^{\mathrm{aug}}&=(o_t,\ell,c_i,\mathbf{A}_t),\\
        \widehat{\mathbf{A}}_t&\sim\pi_{\boldsymbol{\theta}}(\cdot\mid o_t,\ell,c_i).
    \end{aligned}
    \label{eq:policy}
\end{equation}
Here $\widehat{\mathbf{A}}_t$ is the predicted action chunk, and $\mathrm{aug}$ marks context augmentation. The parameters $\boldsymbol{\theta}$ are shared across systems and learned jointly with context extraction; the context supplies information about the corresponding system's observation and execution characteristics.

\subsubsection{Cross-Embodiment Policy Deployment and Transfer}

After training, a target system $e_*$ provides its own context $c_*$. The shared policy generates actions conditioned on this context:
\begin{equation}
    \widehat{\mathbf{A}}_t\sim
    \pi_{\boldsymbol{\theta}}(\cdot\mid o_t,\ell,c_*),
    \label{eq:deployment}
\end{equation}
where the learned parameters $\boldsymbol{\theta}$ remain fixed. Target interactions change the context without updating the parameters.

We consider four transfer settings: (i) unseen dynamics configurations; (ii) unseen observation configurations; (iii) unseen task--embodiment combinations, where the task and embodiment are individually represented in training but their combination is held out; and (iv) robot embodiments excluded from cross-embodiment policy training. These settings examine whether transferable task knowledge can be reused under changes in observation mappings, control responses, and robot embodiments.

Appendix~\ref{app:system-context-theory} provides a local analysis of command ambiguity and the role of interaction-derived system context.

\subsection{Training Subsets and Interaction Donors}
\label{app:training-subsets}
\begin{table}[!ht]
\centering
\caption{\textbf{Training demonstration allocations.}
Source denotes the four non-UR5 embodiments; counts are balanced across
the included source embodiments. Simulation task counts are can
transfer/bottle shaking; real-world task counts follow Snack
Packing/Drawstring Tightening/Cup Stacking. Std./Obs./Dyn. denote
standard, observation-varying, and dynamics-varying demonstrations.}
\label{tab:training-allocations}
\label{tab:benchmark-coverage}
\fontsize{7}{8}\selectfont
\setlength{\tabcolsep}{3pt}
\renewcommand{\arraystretch}{1.05}
\setlength{\aboverulesep}{0.2ex}
\setlength{\belowrulesep}{0.2ex}
\renewcommand{\tabularxcolumn}[1]{m{#1}}
\begin{tabularx}{\linewidth}{@{}>{\raggedright\arraybackslash}Xccccc@{}}
\toprule
\tableheadcell{Setting} & \tableheadcell{Total}
& \tableheadcell{Source} & \tableheadcell{UR5}
& \tableheadcell{Task counts} & \tableheadcell{Std./Obs./Dyn.} \\
\midrule
\multicolumn{6}{@{}l}{\textbf{Simulation: single- and mixed-embodiment learning}} \\
S200 & 200 & 0 & 200 & 100/100 & 40/80/80 \\
S500 & 500 & 0 & 500 & 250/250 & 100/200/200 \\
S1000 & 1,000 & 0 & 1,000 & 500/500 & 200/400/400 \\
M500 & 500 & 400 & 100 & 250/250 & 100/200/200 \\
M1000 & 1,000 & 800 & 200 & 500/500 & 200/400/400 \\
\midrule
\multicolumn{6}{@{}l}{\textbf{Simulation: embodiment and task--embodiment transfer}} \\
Z800 & 800 & 800 & 0 & 400/400 & 160/320/320 \\
Z1600 & 1,600 & 1,600 & 0 & 800/800 & 320/640/640 \\
F810 & 810 & 800 & 10 & 405/405 & 170/320/320 \\
F1610 & 1,610 & 1,600 & 10 & 805/805 & 330/640/640 \\
Pair900 & 900 & 800 & 100 & 400/500 & 180/360/360 \\
\midrule
\multicolumn{6}{@{}l}{\textbf{Real-world learning}} \\
Single (one pair) & 50 & \textemdash & \textemdash & 50 (one task) & \textemdash \\
Per-task mixed (three platforms) & 150 & \textemdash & \textemdash & 150 (one task) & \textemdash \\
Held-out pairs (six training pairs) & 300 & \textemdash & \textemdash & 100/100/100 & \textemdash \\
\bottomrule
\end{tabularx}
\end{table}

\paragraph{M1000 composition.}
M1000 has 100 demonstrations for each task--embodiment pair:
20 standard, 40 observation-varying, and 40 dynamics-varying.
Table~\ref{tab:training-configurations} lists the configuration-level
allocation. M500 uses the same configurations with half as many
demonstrations per configuration. Action minibatches sample valid
action start positions, so sampling frequencies follow the numbers
of valid starts in the trajectories.

\begin{table}[!ht]
\centering
\caption{\textbf{Configuration allocations in M and Z/F datasets.}
Counts are demonstrations per task--embodiment pair for each listed
configuration. M500/M1000 cover five embodiments; the Z/F columns give
source-only allocations for ALOHA, ARX X5, Franka, and Piper.
All settings cover both tasks.
Std./Obs./Dyn. denote standard, observation, and dynamics configurations.}
\label{tab:training-configurations}
\fontsize{7}{8}\selectfont
\setlength{\tabcolsep}{3pt}
\renewcommand{\arraystretch}{1.05}
\setlength{\aboverulesep}{0.2ex}
\setlength{\belowrulesep}{0.2ex}
\renewcommand{\tabularxcolumn}[1]{m{#1}}
\begin{tabularx}{\linewidth}{@{}lYcccc@{}}
\toprule
\tableheadcell[2]{Family} & \tableheadcell[2]{Configuration}
& \tableheadcell[2]{M500} & \tableheadcell[2]{M1000}
& \tableheadcell[2]{Z800/F810\\source}
& \tableheadcell[2]{Z1600/F1610\\source} \\
\midrule
Std. & Standard configuration & 10 & 20 & 20 & 40 \\
\midrule
Obs. & Backward base translation & 4 & 8 & 8 & 12 \\
& Higher head camera & 4 & 8 & 8 & 12 \\
& Lower head camera & 4 & 8 & 8 & 12 \\
& Focal-length scale 0.70 & 4 & 8 & 8 & 12 \\
& Focal-length scale 0.85 & 4 & 8 & 8 & 12 \\
& Left camera, offset $(-12,2,0)$ cm & 0 & 0 & 0 & 10 \\
& Left base, translation $(-8,0,0)$ cm & 0 & 0 & 0 & 10 \\
\midrule
Dyn. & Action scale 0.80 & 4 & 8 & 8 & 12 \\
& Dynamics-collection baseline & 4 & 8 & 8 & 12 \\
& Control frequency 20 Hz & 4 & 8 & 8 & 12 \\
& Drive gain 0.70 & 4 & 8 & 8 & 12 \\
& Action smoothing 40 ms & 4 & 8 & 8 & 12 \\
& Action scale 1.20 & 0 & 0 & 0 & 10 \\
& Drive gain 1.30 & 0 & 0 & 0 & 10 \\
\midrule
Total & Per task--embodiment pair & 50 & 100 & 100 & 200 \\
\bottomrule
\end{tabularx}
\end{table}

\paragraph{Training evidence and data budgets.}
For each setting, task action supervision, context donors, auxiliary
supervision, and normalization statistics use only its specified
training demonstrations. A context donor is a different source
trajectory under the recipient's system configuration; a training
trajectory can serve as a donor for other examples. Response supervision
uses independent support and query records under the same system
configuration. Configuration supervision samples records from the
same training subset, with labels defined by embodiment and branch-specific
settings. Context normalization uses one fixed registered window per
training donor with equal record weighting.

Z800 and Z1600 exclude UR5 records from all training evidence.
They contain 200 and 400 demonstrations per source embodiment,
respectively, equally split between can transfer and bottle shaking.
Z1600 includes all Z800 demonstrations and adds four configurations
(Table~\ref{tab:training-configurations}). F810 and F1610 add the same
ten standard UR5 demonstrations, five per task, to the corresponding
source sets.
Pair900 excludes UR5
can transfer while retaining its bottle-shaking demonstrations;
target context at evaluation comes from independent target-system
records. Such evaluation records update context only, with model
parameters and training normalization statistics fixed.

The real-world per-task and held-out-pair studies restrict all
training evidence to their corresponding 150 and 300 demonstrations,
respectively. For held-out pairs, evaluation context comes from the
target platform's observed training tasks under the same system
configuration. Evaluation cells, defined by task, embodiment, and
exact system configuration, are specified separately from the
training allocations.

\section{Implementation}
\label{app:implementation}

INSIDE extracts system context from robot interactions to condition
a vision--language--action (VLA) policy. Measured
motion connects action requests to images: command--response
relationships describe control responses, while motion--image
relationships describe observation mappings. We encode these
relationships into complementary contexts and jointly learn context
extraction and action generation through four policy-conditioning
interfaces (Fig.~\ref{fig:architecture}).

\paragraph{Notation.}
Bold lowercase symbols denote vectors, bold uppercase symbols
matrices or tensors, and bold Greek symbols vector/tensor quantities
or parameters. The observation $o_t$ and total context $c_i$ are
tuples; functions such as $f_i,h_i,E$, and $\pi$ remain unbold.
Action chunks and context matrices stack actions or tokens as rows;
sequence slices retain the corresponding per-step vector symbols.

\subsection{System Identification Sequences}
\label{app:implementation-interaction-evidence}

During policy training, each interaction sequence is a contiguous
window extracted from another demonstration within the current
training subset under the same system configuration $e_i$. The recipient's source demonstration
is excluded from its donor pool. Within the matched embodiment
and configuration group, a donor is sampled uniformly, followed
by a uniform draw over that donor's registered windows. Up to four
window starts per donor are pre-indexed at approximately uniform
positions. Donors may share the recipient's task category.
Within this interaction
record, $j$ indexes control transitions and $k$ indexes sampled
frames or the intervals between them; $t$ elsewhere denotes the
current policy step. A full window has $K=128$ transitions and
$K+1=129$ measured states. We sample $F=16$ head-camera frames at
approximately uniform one-based window-local indices
\[
    t_k=1+\operatorname{round}\!\left(\frac{(k-1)(K-1)}{F-1}\right),
    \qquad k=1,\ldots,F.
\]
Thus, a full window samples states 1 through 128, eight or nine
steps apart; state 129 is used for the last response, not sampled
as an image. Existing caches may use floor instead of rounding;
their stored indices are retained for both images and motion.
For shorter windows with at least $F$ transitions, $K$ in this
rule is replaced by the valid transition count. Writing these
images as $\mathcal I_i=\{\mathbf{I}^{\mathrm{head}}_{t_k}\}_{k=1}^{F}$,
the sequence is
\begin{equation}
    \mathcal S_i=(\mathbf{y}_{1:K+1},\mathbf{a}_{1:K},\Delta t_{1:K},\mathcal I_i),
    \label{eq:interaction-record}
\end{equation}
where $\mathbf{y}_j$ contains measured end-effector poses and gripper states,
$\mathbf{a}_j$ is the recorded Cartesian action request before configuration-dependent command processing, and $\Delta t_j$
is the interval from recorded state $j$ to $j+1$. These intervals follow the nominal source timestamp grid. Shorter sequences are padded,
with padded entries excluded from encoding.

The realized end-effector motion generally deviates from the nominal
motion specified by the Cartesian action request, and this discrepancy
varies across system configurations. These system-dependent command--response
relationships constitute the \emph{dynamics gap}.
We compute measured motion as
$\Delta \mathbf{y}_j=\mathbf{y}_{j+1}\ominus \mathbf{y}_j$.
The operator $\ominus$ subtracts position and gripper values and
computes relative orientation using the $\mathrm{SO}(3)$ logarithm.
Relating these measured changes to corresponding images provides
evidence about the observation mapping.
Physical motion and response residuals are computed before applying
fixed normalization statistics from training donors. The encoder
equations below suppress this normalization for readability;
padded inputs are masked after normalization.

\subsection{Motion-Guided Observation Context}
\label{app:implementation-observation-context}

We use a frozen Visual Geometry Grounded Transformer
(VGGT)~\cite{vggt2025} to jointly encode the sampled images. VGGT
uses a DINOv2-based image tokenizer and is trained to predict camera
intrinsics and extrinsics, depth, and 3D structure. Its features
therefore provide rich visual and geometric cues for learning how
physical motion appears under different camera configurations.
We retain pooled patch features and the camera token from each
frame, then project them to width 256:
\begin{equation}
    \mathbf{V}_k=\operatorname{Proj}(\operatorname{VGGT}(\mathcal I_i)_k)
    \in\mathbb R^{17\times256}.
    \label{eq:visual-features}
\end{equation}
Here $\mathbf{V}_k$ contains 16 pooled patch tokens and one camera token;
$\operatorname{Proj}$ includes pooling and linear projection.
The set $\mathcal I_i$ contains interaction-history head-camera frames,
whereas $\mathbf{I}_t$ denotes the current three-view policy input.

For adjacent sampled frames, we compute
$\Delta \mathbf{y}_k^{\mathrm{frame}}=\mathbf{y}_{t_{k+1}}\ominus \mathbf{y}_{t_k}$
(denoted $\Delta\mathbf{y}_k$ in the main text). A small multi-layer
perceptron (MLP) turns the measured state and motion into a query,
which reads visual features from both frames as defined in
Eq.~\eqref{eq:observation-context}. The MLP concatenates its input
vectors along the feature dimension; semicolons in
$[\mathbf{V}_k;\mathbf{V}_{k+1}]$ and $\mathbf{C}_i^{\mathrm{obs}}$ denote token concatenation.
We suppress the fixed record index $i$
on the frame-level outputs $\mathbf{c}_k^{\mathrm{obs}}$.

For the one-based window-local indices, the dimensionless frame
position and sampling span are
\begin{equation}
    \begin{aligned}
        D&=\max(t_F-1,1),\\
        \rho_k&=\frac{t_k-1}{D},\qquad
        \delta_k=\frac{t_{k+1}-t_k}{D}.
    \end{aligned}
    \label{eq:frame-position-span}
\end{equation}
This is the one-based form of the implementation's normalized
zero-based source-step offsets; these features are not elapsed
seconds. Cross-attention uses the motion query to read keys
and values from the paired visual tokens. Collecting the interval
outputs gives
$\mathbf{C}_i^{\mathrm{obs}}=[\mathbf{c}_1^{\mathrm{obs}};\ldots;\mathbf{c}_{F-1}^{\mathrm{obs}}]$,
with $F-1=15$ tokens of width 256, one per adjacent-frame interval.
This readout associates visual
changes with measured motion, providing observation context
for policy learning.

\subsection{Temporal Dynamics Context}
\label{app:implementation-response-context}

The dynamics branch models the relationship between Cartesian
action requests and measured responses. We define
$f_{\mathrm{nom}}(\mathbf{y}_j,\mathbf{a}_j)$ as the next state under
\emph{ideal command realization}: translation increments are added
to the current position, rotation increments are left-composed with
the current orientation, and the gripper reaches its absolute target.
The resulting response residual is defined in
Eq.~\eqref{eq:response-residual}. It captures the full request-to-response
relationship, including scaling, delay, smoothing, and low-level control.
Since pose increments are specified per control step, nominal realization
does not multiply them by $\Delta t_j$.

For arm $b\in\{\mathrm L,\mathrm R\}$, let $\mathbf{p}_j^b$ be its measured position and
$\mathbf{a}_j^{\mathrm p,b}$ the translation component of its recorded action request.
The translational residual is
$\mathbf{r}_j^{\mathrm p,b}=(\mathbf{p}_{j+1}^b-\mathbf{p}_j^b)-\mathbf{a}_j^{\mathrm p,b}$, the difference between
realized and requested displacement. Sequences of these residuals describe how
tracking, filtering, and delay affect command execution.

An MLP embeds the state, request, and residual of each transition.
Timing features use recorded transition intervals and accumulated
recorded time $T_j=\sum_{u<j}\Delta t_u$:
\begin{equation}
    \mathbf{z}_j=\operatorname{MLP}([\mathbf{y}_j,\mathbf{a}_j,\mathbf{r}_j,\log\Delta t_j])
        +\operatorname{TimeEnc}(T_j,\Delta t_j).
    \label{eq:dynamics-input}
\end{equation}
A two-layer temporal Transformer encodes dependencies across
transitions. Eight learned queries then cross-attend to the encoded
history, compressing it into eight 256-dimensional dynamics-context
tokens as defined in Eq.~\eqref{eq:response-context}.

The resampler performs attention-based readout over the encoded
history. Its normalized output contains eight 256-dimensional
tokens describing the system's effective control response.

\subsection{Context Conditioning for Cross-Embodiment Policies}
\label{app:implementation-context-conditioning}

Our cross-embodiment VLA combines a Qwen3-VL-2B vision--language
backbone~\cite{qwen2025} with a GR00T-style flow-based action
expert~\cite{groot2025}. The system context
$c_i=(\mathbf{C}_i^{\mathrm{obs}},\mathbf{C}_i^{\mathrm{dyn}})$ can participate in
visual--language processing, action generation, or both.
We compare four interfaces for integrating this information:

\begin{itemize}
    \item \textbf{VLM-Prefix}: both contexts are projected
    into the VLM's input-token space and prepended to
    its multimodal input sequence.

    \item \textbf{Split Conditioning}: observation context
    is provided as a VLM prefix, while dynamics context
    is projected and appended to the action expert's
    conditioning sequence.

    \item \textbf{Action Cross-Attention}: both contexts
    are projected and appended to the action expert's
    conditioning sequence, where they are read by its
    existing cross-attention blocks.

    \item \textbf{Late-Fusion}: gated residual attention
    updates the head-camera tokens after the VLM using
    observation context, and the action hidden states
    after the action Transformer using dynamics context.
\end{itemize}

All four designs use identical context-encoder architectures, complete
context-token sequences, training data, and learning objectives;
the modules of each model are jointly trained.
RQ1 compares the task performance of these four interfaces;
subsequent INSIDE experiments use Action Cross-Attention.

\subsection{Joint Learning Objectives}
\label{app:implementation-training-objectives}

\paragraph{Action learning.}
We train the policy using conditional flow matching~\cite{flow2022}.
Within this training paragraph, $\mathbf{A}$ is shorthand for the normalized
representation of the demonstrated action chunk $\mathbf{A}_t$. Given
Gaussian noise
$\boldsymbol{\epsilon}\sim\mathcal N(0,\mathbf{I})$, we interpolate
$\mathbf{A}_\tau=(1-\tau)\boldsymbol{\epsilon}+\tau \mathbf{A}$. Flow time $\tau\in[0,1]$
is dimensionless and distinct from physical control time and the
smoothing constant $\tau_{\mathrm{smooth}}$ in Appendix~\ref{app:benchmark}.
It follows the base policy's training sampler. The policy predicts
the chunk-velocity matrix
$\widehat{\mathbf{U}}=v_{\boldsymbol{\theta}}(\mathbf{A}_\tau,\tau\mid o_t,\ell,c_i)$ and minimizes
the flow-velocity error in Eq.~\eqref{eq:action-loss}.
Noise and predicted velocity share the normalized chunk's shape,
including padding; $\mathbf{I}$ is the identity covariance after vectorization.

The binary mask $\mathbf{M}^{A}$ excludes invalid chunk entries and padded
action dimensions. The MSE in Eq.~\eqref{eq:action-loss} is
\begin{equation}
    \operatorname{MSE}(\widehat{\mathbf{U}},\mathbf{A}-\boldsymbol{\epsilon})
        =\frac{\|\mathbf{M}^{A}\odot(\widehat{\mathbf{U}}-\mathbf{A}+\boldsymbol{\epsilon})\|_F^2}
               {\sum \mathbf{M}^{A}+\eta},\qquad \eta=10^{-6}.
    \label{eq:masked-action-mse}
\end{equation}
Here $\odot$ denotes elementwise multiplication; the numerator sums
squared errors and the denominator counts valid coordinates across
the sampled action batch. Action supervision jointly trains the policy,
context encoders, and conditioning modules, while VGGT remains frozen.

\paragraph{Cross-trajectory response prediction.}
For record pair $n$, the dynamics context $\mathbf{C}_n^{\mathrm{dyn}}$ is
extracted from a support trajectory and used to predict responses
of an independent query trajectory. The sampler selects different
source-record SHA256 identities within the same exact
\texttt{context\_key}, so support and query records share the
system configuration. Each rank samples $B_r=4$
record pairs, with up to 16 query transitions per pair, without
replacement within each query record.

Let $\mathbf{r}_{n,j}^{\mathrm{qry}}$ be the query trajectory's physical
response residual from Eq.~\eqref{eq:response-residual}. Its
standardized target is
\begin{equation}
    \bar{\mathbf{r}}_{n,j}^{\mathrm{qry}}
        =(\mathbf{r}_{n,j}^{\mathrm{qry}}-\boldsymbol{\mu}_r)
          \oslash\max(\boldsymbol{\sigma}_r,10^{-6}),
    \label{eq:response-standardization}
\end{equation}
where $\boldsymbol{\mu}_r,\boldsymbol{\sigma}_r\in\mathbb R^{14}$ are fixed training-donor
statistics. Division and the maximum are elementwise. Physical
residuals are computed before this normalization; the arithmetic
uses FP32 and invalid padded entries are masked to zero.

The query features $\mathbf{q}_{n,j}^{\mathrm{qry}}$ contain the current
normalized query state and the eight most recent normalized
requests, including the request at transition $j$, with their
log recorded intervals and elapsed record times. They contain
neither target residuals nor a sequence of earlier measured states.
An MLP inside $D_{\boldsymbol{\psi}}$ embeds these features; its query reads
the support dynamics tokens through cross-attention, and an output
MLP predicts the 14-dimensional standardized residual
$\widehat{\bar{\mathbf{r}}}_{n,j}^{\mathrm{qry}}$ in Eq.~\eqref{eq:response-loss}.

The nonempty set $\mathcal J_n$ contains the valid sampled query
transitions. The MSE in Eq.~\eqref{eq:response-loss} averages over
the 14 standardized dimensions and valid queries in $\mathcal J_n$
within each record; the expectation then averages over the $B_r$
records. Thus records have equal weight even when their valid
query counts differ. A record without any valid query raises an
error; padded query slots never enter the denominator. The loss
jointly trains the decoder and dynamics encoder. The response
decoder operates only during training.

\paragraph{Embodiment-aware supervision.}
For each branch $g\in\{\mathrm{obs},\mathrm{dyn}\}$, configuration
labels $\chi_n^g$ combine embodiment identity with branch-specific
observation or dynamics settings, excluding task identity.
The labels serve only as targets for auxiliary representation learning.
The auxiliary batch contains $B_g$
independent records for that branch. Let $\mathbf{M}_n^g$ be the token
validity mask, broadcast across feature coordinates. Define
\begin{equation}
    \begin{aligned}
        \mathbf{F}_n^g&=\mathbf{M}_n^g\odot \mathbf{C}_n^g,\\
        \mathbf{u}_n^g&=\operatorname{L2Norm}(\operatorname{vec}(\mathbf{F}_n^g)),\\
        \mathbf{h}_{n,\mathrm{cls}}^g&=\operatorname{vec}
            \bigl(\mathbf{M}_n^g\odot\operatorname{LN}(\mathbf{F}_n^g)\bigr),\\
        P_g(\cdot\mid \mathbf{C}_n^g)
            &=\operatorname{softmax}(\mathbf{W}_g\mathbf{h}_{n,\mathrm{cls}}^g+\mathbf{b}_g).
    \end{aligned}
    \label{eq:context-supervision-readouts}
\end{equation}
Layer normalization operates on each 256-dimensional token.
The operator $\operatorname{vec}$ flattens in token order, and
$\mathbf{W}_g,\mathbf{b}_g$ are the learned classifier weights and bias.
Masking both before and after normalization prevents its learned
bias from contributing at padded positions. Classification uses
the flattened normalized tokens, whereas SupCon directly flattens
the masked encoder outputs and applies L2 normalization. SupCon
does not use the classifier's layer normalization or linear head.

Let $\mathcal P_g(n)=\{m\ne n:\chi_m^g=\chi_n^g\}$ be the
same-label positive set. Define
$s_{nm}^g=(\mathbf{u}_n^g)^\top\mathbf{u}_m^g/T_{\mathrm{con}}$ with contrastive
temperature $T_{\mathrm{con}}=0.1$. The two losses are
\begin{equation}
    \begin{aligned}
        \mathcal L_{\mathrm{CE}}^g
            &=-\frac{1}{B_g}\sum_{n=1}^{B_g}
                \log P_g(\chi_n^g\mid \mathbf{C}_n^g),\\
        \mathcal L_{\mathrm{SupCon}}^g
            &=-\frac{1}{B_g}\sum_{n=1}^{B_g}
                \frac{1}{|\mathcal P_g(n)|}
                \sum_{m\in\mathcal P_g(n)}
                \log\frac{\exp(s_{nm}^g)}
                         {\sum_{w\ne n}\exp(s_{nw}^g)}.
    \end{aligned}
    \label{eq:context-supervision}
\end{equation}

The CE reduction is the arithmetic mean of the negative log
probabilities over records with authenticated nonnegative labels
and at least one valid token. Outside the official SupCon batch,
the generic CE path masks records failing either condition and
divides by the eligible-record count clamped to at least one.
With the official CE+SupCon objective, every record must be
eligible, so this reduction is exactly the $B_g$-record mean in
Eq.~\eqref{eq:context-supervision}.

Each rank independently samples up to eight available configuration
classes and four distinct source records per class. Source SHA256
identities must be unique across the branch batch. Consequently,
the positive set $\mathcal P_g(n)$ in
Eq.~\eqref{eq:context-supervision} contains other independent
records with the same label and excludes the anchor itself.
The implementation requires at least one positive for every anchor
and raises an error if this requirement is violated.
For the current four-record-per-class sampler there are three
positives per anchor. The contrastive denominator includes all
other records in this rank-local branch batch, both positives
and negatives, and excludes only self-comparison. Features are
not gathered across GPUs to form additional negatives.

The temperature $T_{\mathrm{con}}=0.1$ scales similarities in the
SupCon logarithm. Its value is independent of the SupCon coefficient
0.1 in Eq.~\eqref{eq:total-loss}. The two branch losses
are averaged equally, regardless of their different token counts.
Eq.~\eqref{eq:total-loss} defines the unweighted
$\mathcal L_{\mathrm{config}}$; the outer $\lambda_c$ in
Eq.~\eqref{eq:total-loss} is applied once.

\paragraph{Overall objective.}
The complete action and auxiliary objective is given in
Eq.~\eqref{eq:total-loss}.

The auxiliary weights follow
$\lambda_r=0.01\min(1,n_r/1000)$ and
$\lambda_c=0.01\min(1,n_c/1000)$, where $n_r$ and $n_c$ count
the calls to the response and configuration auxiliary modules,
respectively. The auxiliary warmups use these call counts
independently of the optimizer's learning-rate warmup.
All four conditioning interfaces use the same training objective.

\subsection{Frozen Target-System Deployment}
\label{app:implementation-frozen-deployment}

At deployment, target-system interactions provide context while
all model parameters remain fixed.
The encoded context conditions each policy query and can be
cached and reused across tasks under an unchanged system
configuration. A configuration change requires new interaction
data to refresh the context.

For seen configurations, multiple registered windows from the
demonstration-based training context bank form a context pool for each
task--embodiment--configuration cell. For each evaluation rollout,
one window is selected and its encoded context is reused for all
policy predictions. Both branches encode that same window.

The formal evaluation server uses an LRU cache for detached
encoder outputs and validity masks, keyed by context identity,
branch, device, and dtype. Queries selecting the same window reuse
its 15 observation and eight dynamics tokens before interface-specific projection
and fusion. The VLM, conditioning interface, and action generation
still run for each query. The cache records hits and misses.

\subsection{Training and Evaluation Protocol}
\begin{table}[!ht]
\centering
\caption{\textbf{Training and inference settings.}
The first block summarizes policy comparisons and the encoder
visualization. The second gives the simulation INSIDE optimizer
settings. LR: learning rate; BF16: bfloat16 precision.}
\label{tab:training-settings}
\fontsize{7}{8}\selectfont
\setlength{\tabcolsep}{3pt}
\renewcommand{\arraystretch}{1.05}
\setlength{\aboverulesep}{0.2ex}
\setlength{\belowrulesep}{0.2ex}
\renewcommand{\tabularxcolumn}[1]{m{#1}}
\begin{tabularx}{\linewidth}{@{}>{\raggedright\arraybackslash}m{0.28\linewidth}Y@{}}
\toprule
\tableheadcell{Setting} & \tableheadcell{Value} \\
\midrule
\multicolumn{2}{@{}l}{\textbf{Training budgets and execution}} \\
Simulation policies & 20k updates; global batch 64; seeds 42, 43, 44; eight A100 GPUs \\
Real-world policies & 20k updates; global batch 64; one training seed; eight A100 GPUs \\
Context visualization & 40k updates; supervision variants in Appendix~\ref{app:context-analysis} \\
Real-world inference & One RTX 4090 GPU \\
Policy execution & 16-action chunk; eight executed actions; four flow-integration steps \\
\midrule
\multicolumn{2}{@{}l}{\textbf{Simulation INSIDE optimizer}} \\
Optimizer & AdamW \\
LR & Action expert: $10^{-4}$; VLM backbone: $10^{-5}$ \\
Precision & BF16 \\
Weight decay & $10^{-5}$ \\
LR warm-up & 1,000 optimizer updates \\
Gradient norm clipping & 1.0 \\
\bottomrule
\end{tabularx}
\end{table}

Table~\ref{tab:training-settings} summarizes training budgets,
execution, and the simulation optimizer. The four INSIDE interfaces
share 15 observation and eight dynamics tokens, interaction-donor
windows, and action, response-prediction, CE, and SupCon objectives.
Their encoder and conditioning weights are trained independently.
Pooled and Robot-ID use action supervision.

\paragraph{Baseline roles.}
Pooled is the direct mixed-demonstration control without
interaction-derived context, and Robot-ID adds an embodiment-configuration
embedding. The four context interfaces compare injection routes
using the same encoder architectures and objectives, with
independently trained weights. Generic-History provides the
interaction-history-conditioned comparison under the same
demonstration sets and training budget (Table~\ref{tab:conditioning}).

Every policy receives three RGB views and 14-dimensional measured
proprioception. Appendix~\ref{app:complete-results} specifies success
measurement, evaluation coverage, and aggregation across training seeds.

\section{Complete RQ1/RQ2 Results}
\label{app:complete-results}
\label{app:data-results}

\subsection{Evaluation Coverage}
An evaluation cell is defined by a task, an embodiment, and an
exact system configuration. A scene fixes the task initialization
within that cell. Table~\ref{tab:app-evaluation-scope} summarizes
the evaluated panels. Success rate is the fraction of valid rollouts
that trigger the benchmark success predicate at least once.
Rollouts terminate on task completion or their execution budget.

All planned scene seeds are attempted. During reset, the simulator
advances 2,000 settling physics steps and records 500 further steps.
If an actor's orientation differs from its final orientation by more
than $3^\circ$ within the last 200 steps, the check raises
\texttt{UnStableError} before the first policy query. Excluded records
have zero policy queries and no executed action chunks. All 21 RQ1
method--seed models share the same 48 excluded scenes. Completed
task failures remain in the denominator.

For each training seed, group and overall rates divide total
successes by total valid rollouts. Reported means average these
seed-specific rates; sample standard deviations use the $n-1$
denominator. Means are percentages and standard deviations are
in percentage points. For the common-denominator panels in
Tables~\ref{tab:data-efficiency}--\ref{tab:mechanisms}, the mean
also equals aggregate successes divided by aggregate valid rollouts.
Fractional mean success counts represent averages over three seeds.
We retain exact counts during calculation and round only the
displayed percentages.

\begin{table}[htbp]
\centering
\caption{\textbf{Evaluation coverage.} Counts are per method and training seed. A scene is a fixed task initialization within an exact configuration; training seeds reuse the same scene identities.}
\label{tab:app-evaluation-scope}
{\fontsize{7}{8}\selectfont
\setlength{\tabcolsep}{3pt}
\renewcommand{\arraystretch}{1.05}
\begin{tabular}{@{}lllrrr@{}}
\toprule
Study & Tasks & Embodiments & Cells & Planned & Valid \\
\midrule
RQ1 & Can transfer; bottle shaking & Five embodiments & 27 & 540 & 492 \\
RQ2 & Can transfer & UR5 & 3 & 60 & 60 \\
RQ3: OOD13 & Can transfer; bottle shaking & Five embodiments & 13 & 260 & 253 \\
RQ3: Pair900 & Can transfer & UR5 & 3 & 60 & 58 \\
RQ4 & Can transfer & Five embodiments & 20 & 400 & 398 \\
\bottomrule
\end{tabular}
}
\end{table}

The RQ1 comparison uses 27 cells, 540 planned rollouts, 492 valid
rollouts, and 48 initialization exclusions per model and seed.
Table~\ref{tab:app-cell-key} lists the exact configurations and
per-cell counts. Can transfer has five standard, seven observation,
and eight dynamics cells, with 100/139/159 valid scenes; bottle
shaking has one standard, two observation, and four dynamics
cells, with 15/24/55 valid scenes. The 20 can-transfer cells are
also the RQ4 panel. The three RQ2 cells are UR5 can transfer under
the standard configuration, high head camera, and 40~ms smoothing.
Pair900 evaluates the same three physical configurations with its
own scene seeds, retaining 20/18/20 valid trials, respectively.

{\fontsize{7}{8}\selectfont
\setlength{\tabcolsep}{3pt}
\renewcommand{\arraystretch}{1.05}
\begin{longtable}{@{}rllllrrr@{}}
\caption{\textbf{RQ1 evaluation cells.} Each row specifies a task, embodiment, and exact configuration; unlisted parameters retain standard settings. All 21 method--seed models share the listed scenes. Plan, Valid, and Init. give planned trials, valid trials, and initialization exclusions per model. Std./Obs./Dyn. denote standard, observation-varying, and dynamics-varying configurations. The 20 can-transfer rows also form the RQ4 panel.}\label{tab:app-cell-key}\\
\toprule
Cell & Task & Embodiment & Family & Exact variation & Plan & Valid & Init. \\
\midrule
\endfirsthead
\multicolumn{8}{l}{\tablename~\thetable\ (continued)}\\
\toprule
Cell & Task & Embodiment & Family & Exact variation & Plan & Valid & Init. \\
\midrule
\endhead
\midrule
\multicolumn{8}{r}{Continued on next page}\\
\endfoot
\bottomrule
\endlastfoot
0 & Can transfer & ALOHA & Std. & Standard & 20 & 20 & 0 \\
1 & Can transfer & ALOHA & Obs. & Head camera high & 20 & 20 & 0 \\
2 & Can transfer & ALOHA & Dyn. & Smoothing 40 ms & 20 & 20 & 0 \\
3 & Bottle shaking & ALOHA & Std. & Standard & 20 & 15 & 5 \\
4 & Can transfer & ARX X5 & Std. & Standard & 20 & 20 & 0 \\
5 & Can transfer & ARX X5 & Obs. & Head camera high & 20 & 20 & 0 \\
6 & Can transfer & Franka & Std. & Standard & 20 & 20 & 0 \\
7 & Can transfer & Piper & Std. & Standard & 20 & 20 & 0 \\
8 & Can transfer & Piper & Obs. & Head camera high & 20 & 19 & 1 \\
9 & Can transfer & Piper & Dyn. & Smoothing 40 ms & 20 & 20 & 0 \\
10 & Can transfer & UR5 & Std. & Standard & 20 & 20 & 0 \\
11 & Can transfer & UR5 & Obs. & Head camera high & 20 & 20 & 0 \\
12 & Can transfer & UR5 & Dyn. & Smoothing 40 ms & 20 & 20 & 0 \\
13 & Bottle shaking & ALOHA & Dyn. & Drive gain $\times0.70$ & 20 & 10 & 10 \\
14 & Bottle shaking & ARX X5 & Obs. & Head camera low & 20 & 16 & 4 \\
15 & Bottle shaking & ARX X5 & Dyn. & Drive gain $\times0.70$ & 20 & 14 & 6 \\
16 & Bottle shaking & Piper & Obs. & Focal length $\times0.85$ & 20 & 8 & 12 \\
17 & Bottle shaking & Piper & Dyn. & Action scale $\times0.80$ & 20 & 15 & 5 \\
18 & Can transfer & ALOHA & Obs. & Head camera low & 20 & 20 & 0 \\
19 & Can transfer & ALOHA & Dyn. & Action scale $\times0.80$ & 20 & 19 & 1 \\
20 & Can transfer & ARX X5 & Obs. & Head camera low & 20 & 20 & 0 \\
21 & Can transfer & ARX X5 & Dyn. & Control 20 Hz & 20 & 20 & 0 \\
22 & Bottle shaking & ARX X5 & Dyn. & Control 20 Hz & 20 & 16 & 4 \\
23 & Can transfer & Franka & Dyn. & Action scale $\times0.80$ & 20 & 20 & 0 \\
24 & Can transfer & Piper & Obs. & Focal length $\times0.85$ & 20 & 20 & 0 \\
25 & Can transfer & Piper & Dyn. & Action scale $\times0.80$ & 20 & 20 & 0 \\
26 & Can transfer & UR5 & Dyn. & Action scale $\times0.80$ & 20 & 20 & 0 \\
\end{longtable}
}

Table~\ref{tab:app-ood-cells} identifies the 13 OOD configurations,
including their task and embodiment coverage. Observation
combinations include one ARX X5 bottle-shaking cell; the other
12 cells evaluate can transfer.

{\fontsize{7}{8}\selectfont
\setlength{\tabcolsep}{3pt}
\renewcommand{\arraystretch}{1.05}
\begin{longtable}{@{}rllllr@{}}
\caption{\textbf{Unseen-configuration evaluation cells.} Comb. denotes unseen combinations of observed factors; Extrap. denotes values beyond the training ranges. Obs./Dyn. denote observation/dynamics variations. Unlisted parameters retain standard settings. Each cell has 20 planned trials per seed; valid/planned totals are 75/80, 59/60, 40/40, and 79/80 for Obs. Comb., Obs. Extrap., Dyn. Comb., and Dyn. Extrap., respectively.}\label{tab:app-ood-cells}\\
\toprule
Cell & Task & Embodiment & Stratum & Exact variation & Planned \\
\midrule
\endfirsthead
\multicolumn{6}{l}{\tablename~\thetable\ (continued)}\\
\toprule
Cell & Task & Embodiment & Stratum & Exact variation & Planned \\
\midrule
\endhead
\midrule
\multicolumn{6}{r}{Continued on next page}\\
\endfoot
\bottomrule
\endlastfoot
0 & Can transfer & ALOHA & Obs. Comb. & Head camera high + focal $\times0.85$ & 20 \\
1 & Can transfer & ALOHA & Obs. Extrap. & Focal length $\times0.60$ & 20 \\
2 & Can transfer & ALOHA & Dyn. Comb. & Action scale $\times0.80$ + smoothing 40 ms & 20 \\
3 & Can transfer & ALOHA & Dyn. Extrap. & Smoothing 80 ms & 20 \\
4 & Can transfer & Piper & Obs. Comb. & Head camera high + focal $\times0.85$ & 20 \\
5 & Can transfer & Piper & Obs. Extrap. & Focal length $\times0.60$ & 20 \\
6 & Can transfer & Piper & Dyn. Comb. & Action scale $\times0.80$ + smoothing 40 ms & 20 \\
7 & Can transfer & Piper & Dyn. Extrap. & Smoothing 80 ms & 20 \\
12 & Can transfer & ARX-X5 & Obs. Comb. & Head camera high + focal $\times0.85$ & 20 \\
13 & Can transfer & ARX-X5 & Obs. Extrap. & Focal length $\times0.60$ & 20 \\
16 & Bottle shaking & ARX-X5 & Obs. Comb. & Head camera high + focal $\times0.85$ & 20 \\
23 & Can transfer & Franka & Dyn. Extrap. & Smoothing 80 ms & 20 \\
35 & Can transfer & UR5 & Dyn. Extrap. & Smoothing 80 ms & 20 \\
\end{longtable}
}

\subsection{Complete Interface Comparisons}
Table~\ref{tab:app-rq1-seeds} reports each training seed's success
count and the mean with sample standard deviation. The task/family
and embodiment breakdowns in Tables~\ref{tab:app-rq1-task-config}
and~\ref{tab:app-rq1-body} use the same 27-cell panel.

\begin{table}[htbp]
\centering
\caption{\textbf{Interface results by training seed.} M1000 models are evaluated on the 27-cell panel. Entries are successes/valid rollouts; the final column reports mean success (\%) $\pm$ sample standard deviation (SD) across the three seeds. SD is in percentage points.}
\label{tab:app-rq1-seeds}
{\fontsize{7}{8}\selectfont
\setlength{\tabcolsep}{3pt}
\renewcommand{\arraystretch}{1.05}
\begin{tabular}{@{}lrrrr@{}}
\toprule
Method & Seed 42 & Seed 43 & Seed 44 & Mean $\pm$ SD (\%) \\
\midrule
Pooled & 161/492 & 170/492 & 197/492 & 35.8\,$\pm$\,3.8 \\
Robot-ID & 190/492 & 180/492 & 180/492 & 37.3\,$\pm$\,1.2 \\
Generic-History & 203/492 & 160/492 & 227/492 & 40.0\,$\pm$\,6.9 \\
VLM-Prefix & 170/492 & 218/492 & 195/492 & 39.5\,$\pm$\,4.9 \\
Split Conditioning & 165/492 & 168/492 & 180/492 & 34.8\,$\pm$\,1.6 \\
Late-Fusion & 191/492 & 159/492 & 193/492 & 36.8\,$\pm$\,3.9 \\
Action Cross-Attention & 246/492 & 231/492 & 291/492 & 52.0\,$\pm$\,6.3 \\
\bottomrule
\end{tabular}
}
\end{table}

{\fontsize{7}{8}\selectfont
\setlength{\tabcolsep}{3pt}
\renewcommand{\arraystretch}{1.05}
\begin{longtable}{@{}lllrrrr@{}}
\caption{\textbf{Interface results by task and configuration family.} Entries are successes/valid rollouts on the cells in Table~\ref{tab:app-cell-key}; the final column reports mean success (\%) $\pm$ sample standard deviation (SD, in percentage points) across three seeds. Std./Obs./Dyn. denote standard, observation-varying, and dynamics-varying configurations.}\label{tab:app-rq1-task-config}\\
\toprule
Task & Family & Method & Seed 42 & Seed 43 & Seed 44 & Mean $\pm$ SD (\%) \\
\midrule
\endfirsthead
\multicolumn{7}{l}{\tablename~\thetable\ (continued)}\\
\toprule
Task & Family & Method & Seed 42 & Seed 43 & Seed 44 & Mean $\pm$ SD (\%) \\
\midrule
\endhead
\midrule
\multicolumn{7}{r}{Continued on next page}\\
\endfoot
\bottomrule
\endlastfoot
Can transfer & Std. & Pooled & 32/100 & 33/100 & 51/100 & 38.7\,$\pm$\,10.7 \\
Can transfer & Std. & Robot-ID & 44/100 & 33/100 & 42/100 & 39.7\,$\pm$\,5.9 \\
Can transfer & Std. & Generic-History & 46/100 & 34/100 & 55/100 & 45.0\,$\pm$\,10.5 \\
Can transfer & Std. & VLM-Prefix & 46/100 & 51/100 & 33/100 & 43.3\,$\pm$\,9.3 \\
Can transfer & Std. & Split Conditioning & 39/100 & 31/100 & 40/100 & 36.7\,$\pm$\,4.9 \\
Can transfer & Std. & Late-Fusion & 41/100 & 28/100 & 46/100 & 38.3\,$\pm$\,9.3 \\
Can transfer & Std. & Action Cross-Attention & 47/100 & 45/100 & 59/100 & 50.3\,$\pm$\,7.6 \\
Can transfer & Obs. & Pooled & 37/139 & 38/139 & 43/139 & 28.3\,$\pm$\,2.3 \\
Can transfer & Obs. & Robot-ID & 43/139 & 32/139 & 41/139 & 27.8\,$\pm$\,4.2 \\
Can transfer & Obs. & Generic-History & 42/139 & 20/139 & 52/139 & 27.3\,$\pm$\,11.8 \\
Can transfer & Obs. & VLM-Prefix & 26/139 & 50/139 & 39/139 & 27.6\,$\pm$\,8.6 \\
Can transfer & Obs. & Split Conditioning & 24/139 & 34/139 & 39/139 & 23.3\,$\pm$\,5.5 \\
Can transfer & Obs. & Late-Fusion & 43/139 & 31/139 & 34/139 & 25.9\,$\pm$\,4.5 \\
Can transfer & Obs. & Action Cross-Attention & 50/139 & 39/139 & 73/139 & 38.8\,$\pm$\,12.5 \\
Can transfer & Dyn. & Pooled & 46/159 & 38/159 & 46/159 & 27.3\,$\pm$\,2.9 \\
Can transfer & Dyn. & Robot-ID & 42/159 & 47/159 & 42/159 & 27.5\,$\pm$\,1.8 \\
Can transfer & Dyn. & Generic-History & 50/159 & 49/159 & 56/159 & 32.5\,$\pm$\,2.4 \\
Can transfer & Dyn. & VLM-Prefix & 43/159 & 58/159 & 60/159 & 33.8\,$\pm$\,5.8 \\
Can transfer & Dyn. & Split Conditioning & 53/159 & 51/159 & 42/159 & 30.6\,$\pm$\,3.7 \\
Can transfer & Dyn. & Late-Fusion & 46/159 & 43/159 & 60/159 & 31.2\,$\pm$\,5.7 \\
Can transfer & Dyn. & Action Cross-Attention & 74/159 & 78/159 & 82/159 & 49.1\,$\pm$\,2.5 \\
Bottle shaking & Std. & Pooled & 10/15 & 12/15 & 9/15 & 68.9\,$\pm$\,10.2 \\
Bottle shaking & Std. & Robot-ID & 11/15 & 13/15 & 12/15 & 80.0\,$\pm$\,6.7 \\
Bottle shaking & Std. & Generic-History & 11/15 & 13/15 & 14/15 & 84.4\,$\pm$\,10.2 \\
Bottle shaking & Std. & VLM-Prefix & 8/15 & 8/15 & 12/15 & 62.2\,$\pm$\,15.4 \\
Bottle shaking & Std. & Split Conditioning & 11/15 & 9/15 & 11/15 & 68.9\,$\pm$\,7.7 \\
Bottle shaking & Std. & Late-Fusion & 9/15 & 10/15 & 11/15 & 66.7\,$\pm$\,6.7 \\
Bottle shaking & Std. & Action Cross-Attention & 14/15 & 12/15 & 11/15 & 82.2\,$\pm$\,10.2 \\
Bottle shaking & Obs. & Pooled & 10/24 & 14/24 & 16/24 & 55.6\,$\pm$\,12.7 \\
Bottle shaking & Obs. & Robot-ID & 14/24 & 15/24 & 11/24 & 55.6\,$\pm$\,8.7 \\
Bottle shaking & Obs. & Generic-History & 12/24 & 15/24 & 15/24 & 58.3\,$\pm$\,7.2 \\
Bottle shaking & Obs. & VLM-Prefix & 12/24 & 19/24 & 16/24 & 65.3\,$\pm$\,14.6 \\
Bottle shaking & Obs. & Split Conditioning & 10/24 & 14/24 & 13/24 & 51.4\,$\pm$\,8.7 \\
Bottle shaking & Obs. & Late-Fusion & 14/24 & 13/24 & 14/24 & 56.9\,$\pm$\,2.4 \\
Bottle shaking & Obs. & Action Cross-Attention & 19/24 & 19/24 & 20/24 & 80.6\,$\pm$\,2.4 \\
Bottle shaking & Dyn. & Pooled & 26/55 & 35/55 & 32/55 & 56.4\,$\pm$\,8.3 \\
Bottle shaking & Dyn. & Robot-ID & 36/55 & 40/55 & 32/55 & 65.5\,$\pm$\,7.3 \\
Bottle shaking & Dyn. & Generic-History & 42/55 & 29/55 & 35/55 & 64.2\,$\pm$\,11.8 \\
Bottle shaking & Dyn. & VLM-Prefix & 35/55 & 32/55 & 35/55 & 61.8\,$\pm$\,3.1 \\
Bottle shaking & Dyn. & Split Conditioning & 28/55 & 29/55 & 35/55 & 55.8\,$\pm$\,6.9 \\
Bottle shaking & Dyn. & Late-Fusion & 38/55 & 34/55 & 28/55 & 60.6\,$\pm$\,9.2 \\
Bottle shaking & Dyn. & Action Cross-Attention & 42/55 & 38/55 & 46/55 & 76.4\,$\pm$\,7.3 \\
\end{longtable}
}

{\fontsize{7}{8}\selectfont
\setlength{\tabcolsep}{3pt}
\renewcommand{\arraystretch}{1.05}
\begin{longtable}{@{}llrrrr@{}}
\caption{\textbf{Interface results by embodiment.} Entries are successes/valid rollouts, aggregated over each embodiment's evaluated tasks and configurations. The final column reports mean success (\%) $\pm$ sample standard deviation (SD, in percentage points) across three seeds.}\label{tab:app-rq1-body}\\
\toprule
Embodiment & Method & Seed 42 & Seed 43 & Seed 44 & Mean $\pm$ SD (\%) \\
\midrule
\endfirsthead
\multicolumn{6}{l}{\tablename~\thetable\ (continued)}\\
\toprule
Embodiment & Method & Seed 42 & Seed 43 & Seed 44 & Mean $\pm$ SD (\%) \\
\midrule
\endhead
\midrule
\multicolumn{6}{r}{Continued on next page}\\
\endfoot
\bottomrule
\endlastfoot
ALOHA & Pooled & 35/124 & 28/124 & 27/124 & 24.2\,$\pm$\,3.5 \\
ALOHA & Robot-ID & 37/124 & 34/124 & 49/124 & 32.3\,$\pm$\,6.4 \\
ALOHA & Generic-History & 36/124 & 30/124 & 35/124 & 27.2\,$\pm$\,2.6 \\
ALOHA & VLM-Prefix & 30/124 & 50/124 & 28/124 & 29.0\,$\pm$\,9.8 \\
ALOHA & Split Conditioning & 25/124 & 28/124 & 25/124 & 21.0\,$\pm$\,1.4 \\
ALOHA & Late-Fusion & 38/124 & 23/124 & 38/124 & 26.6\,$\pm$\,7.0 \\
ALOHA & Action Cross-Attention & 59/124 & 55/124 & 66/124 & 48.4\,$\pm$\,4.5 \\
ARX X5 & Pooled & 54/126 & 71/126 & 73/126 & 52.4\,$\pm$\,8.3 \\
ARX X5 & Robot-ID & 72/126 & 76/126 & 59/126 & 54.8\,$\pm$\,7.1 \\
ARX X5 & Generic-History & 74/126 & 59/126 & 80/126 & 56.3\,$\pm$\,8.6 \\
ARX X5 & VLM-Prefix & 58/126 & 79/126 & 67/126 & 54.0\,$\pm$\,8.4 \\
ARX X5 & Split Conditioning & 48/126 & 53/126 & 66/126 & 44.2\,$\pm$\,7.4 \\
ARX X5 & Late-Fusion & 63/126 & 60/126 & 66/126 & 50.0\,$\pm$\,2.4 \\
ARX X5 & Action Cross-Attention & 73/126 & 73/126 & 103/126 & 65.9\,$\pm$\,13.7 \\
Franka & Pooled & 24/40 & 16/40 & 18/40 & 48.3\,$\pm$\,10.4 \\
Franka & Robot-ID & 20/40 & 14/40 & 20/40 & 45.0\,$\pm$\,8.7 \\
Franka & Generic-History & 16/40 & 18/40 & 14/40 & 40.0\,$\pm$\,5.0 \\
Franka & VLM-Prefix & 20/40 & 17/40 & 21/40 & 48.3\,$\pm$\,5.2 \\
Franka & Split Conditioning & 20/40 & 16/40 & 19/40 & 45.8\,$\pm$\,5.2 \\
Franka & Late-Fusion & 23/40 & 14/40 & 15/40 & 43.3\,$\pm$\,12.3 \\
Franka & Action Cross-Attention & 21/40 & 23/40 & 20/40 & 53.3\,$\pm$\,3.8 \\
Piper & Pooled & 16/122 & 24/122 & 34/122 & 20.2\,$\pm$\,7.4 \\
Piper & Robot-ID & 22/122 & 30/122 & 19/122 & 19.4\,$\pm$\,4.7 \\
Piper & Generic-History & 33/122 & 18/122 & 47/122 & 26.8\,$\pm$\,11.9 \\
Piper & VLM-Prefix & 22/122 & 30/122 & 29/122 & 22.1\,$\pm$\,3.6 \\
Piper & Split Conditioning & 23/122 & 22/122 & 23/122 & 18.6\,$\pm$\,0.5 \\
Piper & Late-Fusion & 36/122 & 26/122 & 34/122 & 26.2\,$\pm$\,4.3 \\
Piper & Action Cross-Attention & 34/122 & 28/122 & 47/122 & 29.8\,$\pm$\,8.0 \\
UR5 & Pooled & 32/80 & 31/80 & 45/80 & 45.0\,$\pm$\,9.8 \\
UR5 & Robot-ID & 39/80 & 26/80 & 33/80 & 40.8\,$\pm$\,8.1 \\
UR5 & Generic-History & 44/80 & 35/80 & 51/80 & 54.2\,$\pm$\,10.0 \\
UR5 & VLM-Prefix & 40/80 & 42/80 & 50/80 & 55.0\,$\pm$\,6.6 \\
UR5 & Split Conditioning & 49/80 & 49/80 & 47/80 & 60.4\,$\pm$\,1.4 \\
UR5 & Late-Fusion & 31/80 & 36/80 & 40/80 & 44.6\,$\pm$\,5.6 \\
UR5 & Action Cross-Attention & 59/80 & 52/80 & 55/80 & 69.2\,$\pm$\,4.4 \\
\end{longtable}
}

\subsection{Data Utilization}
Table~\ref{tab:data-efficiency} averages three training seeds on
60 valid UR5 scenes per seed. Table~\ref{tab:app-rq2-counts} gives
their aggregate integer success counts, with a denominator of 180.
The dataset allocations are listed in
Table~\ref{tab:training-allocations}.

\begin{table}[htbp]
\centering
\caption{\textbf{Success counts for data-allocation comparisons.} Entries aggregate successes/valid rollouts across three training seeds, each evaluated on the same 60 UR5 scenes. Table~\ref{tab:data-efficiency} computes percentages from these integer totals and rounds only the displayed rates.}
\label{tab:app-rq2-counts}
{\fontsize{7}{8}\selectfont
\setlength{\tabcolsep}{3pt}
\renewcommand{\arraystretch}{1.05}
\begin{tabular}{@{}lrrrr@{}}
\toprule
Dataset & Pooled & Robot-ID & Generic-History & INSIDE \\
\midrule
S200 & 20/180 & 30/180 & 46/180 & 40/180 \\
S500 & 30/180 & 42/180 & 47/180 & 52/180 \\
S1000 & 39/180 & 43/180 & 48/180 & 74/180 \\
M500 & 55/180 & 46/180 & 66/180 & 102/180 \\
M1000 & 78/180 & 74/180 & 93/180 & 115/180 \\
Z800 & 0/180 & 0/180 & 0/180 & 0/180 \\
Z1600 & 0/180 & 0/180 & 0/180 & 0/180 \\
F810 & 10/180 & 8/180 & 22/180 & 23/180 \\
F1610 & 22/180 & 17/180 & 36/180 & 43/180 \\
\bottomrule
\end{tabular}
}
\end{table}

\paragraph{Training exposure.}
All comparisons use a fixed total update budget. Single models receive
1,280,000 UR5 action samples; the recorded seed-42 Mixed sampler
supplies approximately 201,907 UR5 samples. Pooled and INSIDE
share the action data and sampling rule for each allocation,
while INSIDE additionally optimizes its auxiliary objectives.

\paragraph{Independent standard-only control.}
A separate standard-only Mixed-1000 comparison with seed 42
achieves 27/110 (24.5\%) for Action Cross-Attention and 34/110
(30.9\%) for Pooled. It has 120 planned slots and ten bottle-shaking
initialization exclusions. On its 20 standard UR5 scenes,
Single-200 achieves 6/20, Mixed Pooled 8/20, and Mixed INSIDE
10/20. These results use standard-only training and evaluation.

\section{Transfer Protocols and Results}
\label{app:transfer}

\begin{table}[htbp]
\centering
\caption{\textbf{Transfer training and evaluation protocols.}
All studies use three training seeds. Counts give matched valid
scenes per seed; training allocations are listed in
Table~\ref{tab:training-allocations}.}
\label{tab:app-transfer-protocols}
\fontsize{7}{8}\selectfont
\setlength{\tabcolsep}{3pt}
\renewcommand{\arraystretch}{1.05}
\setlength{\aboverulesep}{0.2ex}
\setlength{\belowrulesep}{0.2ex}
\renewcommand{\tabularxcolumn}[1]{m{#1}}
\begin{tabularx}{\linewidth}{@{}l>{\raggedright\arraybackslash}X>{\raggedright\arraybackslash}X>{\raggedright\arraybackslash}Xr@{}}
\toprule
\tableheadcell{Study} & \tableheadcell{Training set} & \tableheadcell{Evaluation target} & \tableheadcell{Context / parameter use} & \tableheadcell{Valid} \\
\midrule
Unseen configurations & M1000 & 13 configurations on known embodiments & Independent target-configuration records; frozen model & 253 \\
Unseen task--embodiment pair & Pair900 & UR5 can transfer & Independent matched-configuration UR5 bottle-shaking records; frozen model & 58 \\
Zero-shot transfer & Z800 / Z1600 & Held-out UR5 & Target-configuration demonstration context; frozen model & 60 \\
Few-shot transfer & F810 / F1610 & UR5 & Joint training with ten UR5 demonstrations; demonstration context at evaluation & 60 \\
\bottomrule
\end{tabularx}
\end{table}

\paragraph{Frozen configuration transfer.}
Table~\ref{tab:frozen-transfer}(a) evaluates the M1000 models
on 13 task--embodiment--configuration cells. The VLM, action
expert, context encoders, conditioning modules, and training
normalization statistics are fixed during evaluation.
The four groups have 75/59/40/79 valid scenes per seed for
observation combinations, observation extrapolation, dynamics
combinations, and dynamics extrapolation, respectively.

Combination tests join factors seen separately during training:
a raised head camera with focal scale 0.85, or action scale
0.80 with 40~ms smoothing. Extrapolation tests focal scale
0.60 or 80~ms smoothing, beyond the corresponding training
settings. Table~\ref{tab:app-ood-cells} lists each exact cell.

\paragraph{Interaction collection.}
For Table~\ref{tab:frozen-transfer}(a,b), context comes from independent
interaction windows sampled from task demonstrations under the target
configuration. These demonstrations are separate from evaluation
rollouts. Each compared condition begins from the same task
initial state. Each context-enabled policy encodes the raw records
with its own frozen encoder. Observation and dynamics contexts
are matched to the target sensing and control configuration.

\paragraph{Task--embodiment combination protocol.}
Pair900 holds out UR5 can transfer. Its 900 training demonstrations
comprise 200 from each of ALOHA, ARX X5, Franka, and Piper,
plus 100 UR5 bottle-shaking demonstrations. Each task is observed
on the source robots, and UR5 is observed on bottle shaking.
Training context uses independent demonstrations within this subset.
Evaluation covers the standard configuration, a raised head camera,
and 40~ms action smoothing: 60 planned and 58 valid scenes per seed.
The frozen policy extracts context only from independent UR5
bottle-shaking demonstrations under the matched configuration.
The real-world counterpart holds out the three diagonal pairs
specified in Appendix~\ref{app:realworld}.

\paragraph{Held-out-embodiment data allocation.}
Table~\ref{tab:data-efficiency}(c) excludes UR5 from the source
demonstrations. Z800 and Z1600 use four source embodiments;
F810 and F1610 additionally include ten UR5 demonstrations
during joint policy training. Source allocations and added
configurations are listed in Table~\ref{tab:training-configurations}.
For Z/F evaluation, context comes from target-configuration task
demonstrations separate from the evaluation rollouts. One selected
window is used throughout each rollout, with model parameters and
training normalization statistics fixed.

\paragraph{Unseen configurations for Robot-ID.} Robot-ID uses a learned embedding table indexed by the system configurations represented during training. For an unseen test configuration, we reuse the embedding associated with its nearest available training configuration, determined from the recorded configuration metadata using a fixed matching rule. The embedding table and policy parameters remain frozen during evaluation. Unlike Robot-ID, INSIDE does not require configuration metadata to select its conditioning representation, instead inferring context from target-system interactions.

\section{Context Analysis and Ablations}
\label{app:context-analysis}

\paragraph{Context matching and interventions.}
Table~\ref{tab:mechanisms} averages three
training seeds on can transfer. The Std./Obs./Dyn. groups have
100/139/159 valid scenes per seed. Avg. divides the sum of the
three groups' mean success counts by the sum of their valid
scene counts.
Table~\ref{tab:mechanisms}(a) changes context while fixing the
policy, physical configuration, task scenes, and policy noise.
The matched record is compared with a record of another task
under the same configuration. Mismatches replace observation
context, dynamics context, or both using donor configurations
from the same embodiment (Table~\ref{tab:interventions}).
Matched history and Full objective use the can-transfer results of
the Action Cross-Attention models in Table~\ref{tab:conditioning}.

\begin{table}[htbp]
\centering
\caption{\textbf{Context sources for paired interventions.}
The policy, physical configuration, evaluation scenes, and policy
noise are fixed. Obs. and Dyn. denote observation and dynamics
contexts; mismatched donors come from the same embodiment.}
\label{tab:interventions}
\fontsize{7}{8}\selectfont
\setlength{\tabcolsep}{3pt}
\renewcommand{\arraystretch}{1.05}
\setlength{\aboverulesep}{0.2ex}
\setlength{\belowrulesep}{0.2ex}
\begin{tabular}{@{}ll@{}}
\toprule
\tableheadcell{Condition} & \tableheadcell{Context source/change} \\
\midrule
Matched & Same-configuration donor \\
Different task & Same configuration, other task \\
Obs. mismatch & Replace observation context only \\
Dyn. mismatch & Replace dynamics context only \\
Joint mismatch & Replace both context types \\
\bottomrule
\end{tabular}
\end{table}

\paragraph{Retraining ablations.}
Table~\ref{tab:mechanisms}(b) uses common initialization, data,
and training budgets. The three variants omit motion guidance,
response-prediction supervision, or the combined CE/SupCon
objective. Without motion guidance, the frozen VGGT features
and 15 observation-token outputs are retained, with learned
queries replacing queries conditioned on measured motion.
Each variant is trained independently with its remaining
objectives. The paired interventions instead change the context
input to an already trained, fixed policy.

\paragraph{Context visualization.}
Figure~\ref{fig:context-tsne} uses the same 808 observation and
824 dynamics trajectories for \emph{Without CE/SupCon},
\emph{Without Action Loss}, and \emph{Full}. The three models
use the same encoder architectures and initialization and train
for 40k updates on the expanded two-task dataset spanning five
embodiments and all collected configurations. Response prediction
is retained throughout. \emph{Without CE/SupCon} uses action and
response supervision; \emph{Without Action Loss} uses response
and configuration supervision; \emph{Full} combines all three.
Each model and branch uses one projection, recolored by
configuration and task in the two rows. Marker shapes identify
embodiments. Thus, the two colorings show the same samples
at the same projected coordinates.

\clearpage
\section{Real-World Details}
\label{app:realworld}

\paragraph{Platforms and tasks.}
We evaluate Franka Research~3, Flexiv Rizon~4s, and AgileX NERO
bimanual platforms (Table~\ref{tab:realworld-platforms}). Each
platform supplies a head/workspace view, two wrist views,
measured gripper tool-center-point (TCP) poses, and gripper widths.
Measured and target gripper widths use the same cross-platform convention in millimetres (mm).
Cartesian state poses and action increments refer to these TCPs.
We calibrate TCP and coordinate-frame transforms consistently across
platforms, expressing poses and increments in a right-handed,
$z$-up world frame centered between the arm-base origins.

Table~\ref{tab:app-realworld-protocols} summarizes the two
training and evaluation splits. All training context records,
auxiliary supervision, and normalization statistics come from
the demonstrations in the corresponding training split.
Table~\ref{tab:training-settings} gives training and inference settings.

\begin{table}[htbp]
\centering
\caption{\textbf{Real-world training and evaluation splits.}
Each task--platform pair contributes 50 demonstrations.
Evaluation uses one training seed and 30 trials per method and pair.}
\label{tab:app-realworld-protocols}
\fontsize{8.5}{10.5}\selectfont
\setlength{\tabcolsep}{3pt}
\renewcommand{\arraystretch}{1.12}
\setlength{\aboverulesep}{0.2ex}
\setlength{\belowrulesep}{0.2ex}
\renewcommand{\tabularxcolumn}[1]{m{#1}}
\begin{tabularx}{\linewidth}{@{}>{\raggedright\arraybackslash}m{0.18\linewidth}Y>{\raggedright\arraybackslash}m{0.22\linewidth}Y@{}}
\toprule
\tableheadcell{Study} & \tableheadcell{Methods and training data}
& \tableheadcell{Policy scope} & \tableheadcell{Evaluation pairs} \\
\midrule
Cross-embodiment data utilization
& Single: 50 per pair; Pooled and INSIDE: 150 per task, 50 per platform
& Single: one policy per pair; Pooled and INSIDE: one policy per task
& All nine task--platform pairs \\
Held-out task--embodiment combinations
& Pooled and INSIDE: 300 demonstrations from six observed pairs
& One shared policy per method; each task and platform occurs in two training pairs
& Franka--Snack Packing; Flexiv--Drawstring Tightening; NERO--Cup Stacking \\
\bottomrule
\end{tabularx}
\end{table}

\paragraph{Context and evaluation.}
For held-out pairs, INSIDE obtains context from independent
records of the target platform's observed tasks under the same
system configuration. All model parameters remain fixed during
evaluation. All platforms execute actions at 30~Hz. Trials end
upon task completion or failure. Table~\ref{tab:app-realworld-counts} gives the complete
success counts corresponding to Fig.~\ref{fig:realworld}.

\par\medskip
\noindent\begin{minipage}{\linewidth}
\centering
\captionsetup{hypcap=false}
\captionof{table}{\textbf{Complete real-world success counts.}
(a) Per-task cross-embodiment learning; (b) held-out task--embodiment pairs.
Entries are successes/trials for one training seed. Pooled and INSIDE use the same mixed demonstrations in each study.}
\label{tab:app-realworld-counts}
\fontsize{8.5}{10.5}\selectfont
\setlength{\tabcolsep}{4pt}
\renewcommand{\arraystretch}{1.12}
\setlength{\aboverulesep}{0.2ex}
\setlength{\belowrulesep}{0.2ex}
\renewcommand{\tabularxcolumn}[1]{m{#1}}
\begin{tabularx}{\linewidth}{@{}lYccc@{}}
\toprule
\tableheadcell{Platform} & \tableheadcell{Task}
& \tableheadcell{Single} & \tableheadcell{Pooled} & \tableheadcell{INSIDE} \\
\midrule
\multicolumn{5}{@{}l}{\textbf{(a) Cross-embodiment data utilization}} \\
Franka & Snack Packing & 7/30 & 12/30 & 19/30 \\
Flexiv & Snack Packing & 9/30 & 14/30 & 20/30 \\
NERO & Snack Packing & 4/30 & 6/30 & 14/30 \\
Franka & Drawstring Tightening & 5/30 & 10/30 & 14/30 \\
Flexiv & Drawstring Tightening & 7/30 & 12/30 & 18/30 \\
NERO & Drawstring Tightening & 8/30 & 16/30 & 17/30 \\
Franka & Cup Stacking & 11/30 & 15/30 & 21/30 \\
Flexiv & Cup Stacking & 10/30 & 14/30 & 22/30 \\
NERO & Cup Stacking & 14/30 & 16/30 & 19/30 \\
Total & All nine pairs & 75/270 & 115/270 & 164/270 \\
\midrule
\multicolumn{5}{@{}l}{\textbf{(b) Held-out task--embodiment combinations}} \\
Franka & Snack Packing & \textemdash & 3/30 & 5/30 \\
Flexiv & Drawstring Tightening & \textemdash & 3/30 & 6/30 \\
NERO & Cup Stacking & \textemdash & 5/30 & 9/30 \\
Total & Three held-out pairs & \textemdash & 11/90 & 20/90 \\
\bottomrule
\end{tabularx}
\end{minipage}\par

\clearpage
\subsection{Head-Camera Task Sequences}
\label{app:realworld-head-views}
\begin{figure}[!ht]
\centering
\fontsize{8}{9.2}\selectfont
\setlength{\tabcolsep}{3pt}
\renewcommand{\arraystretch}{1.0}
\renewcommand{\tabularxcolumn}[1]{m{#1}}
\begin{tabularx}{\linewidth}{@{}>{\raggedright\arraybackslash}m{0.14\linewidth}>{\centering\arraybackslash}X@{}}
\multicolumn{2}{@{}l}{\textbf{Franka Research 3}} \\[1pt]
\shortstack[l]{Snack Packing} & \includegraphics[width=\linewidth]{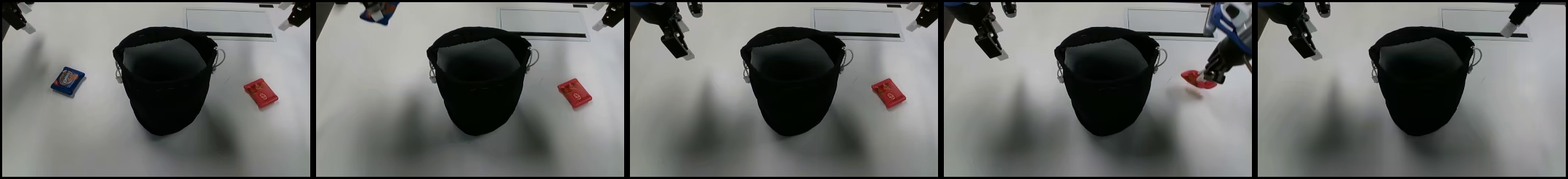} \\[2pt]
\shortstack[l]{Drawstring\\Tightening} & \includegraphics[width=\linewidth]{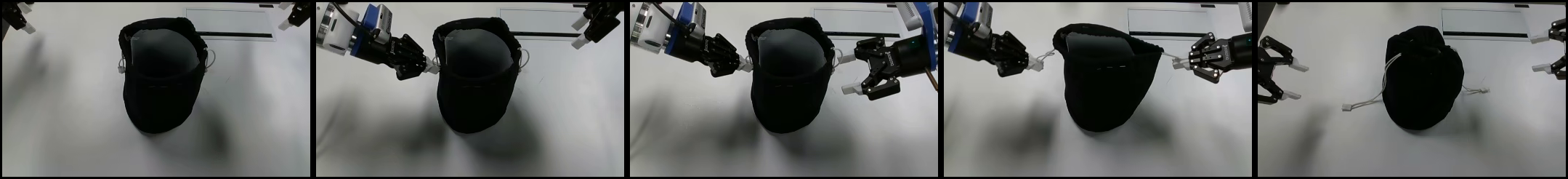} \\[2pt]
\shortstack[l]{Cup Stacking} & \includegraphics[width=\linewidth]{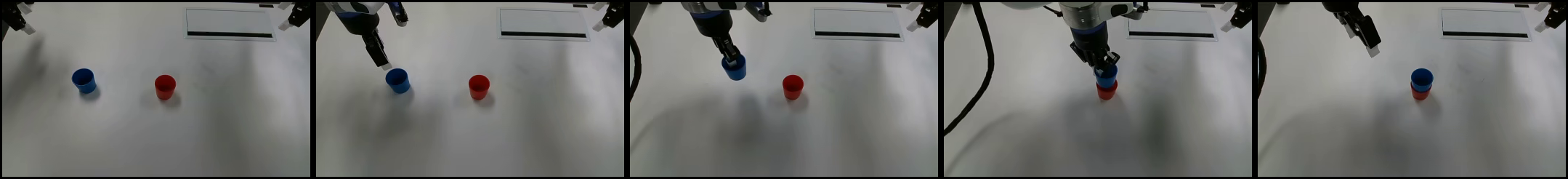} \\[2pt]
\noalign{\vskip2pt}
\multicolumn{2}{@{}l}{\textbf{Flexiv Rizon 4s}} \\[1pt]
\shortstack[l]{Snack Packing} & \includegraphics[width=\linewidth]{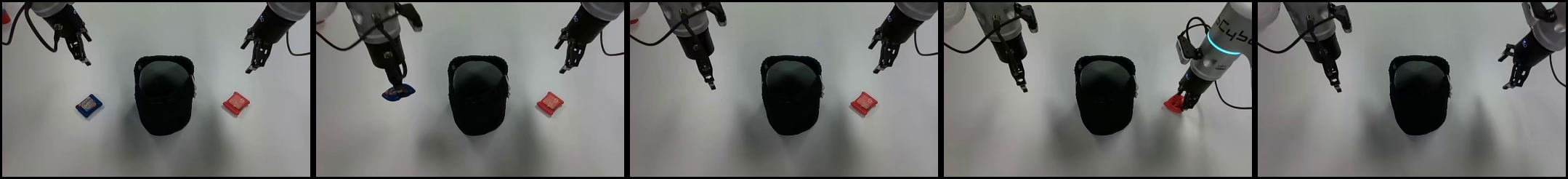} \\[2pt]
\shortstack[l]{Drawstring\\Tightening} & \includegraphics[width=\linewidth]{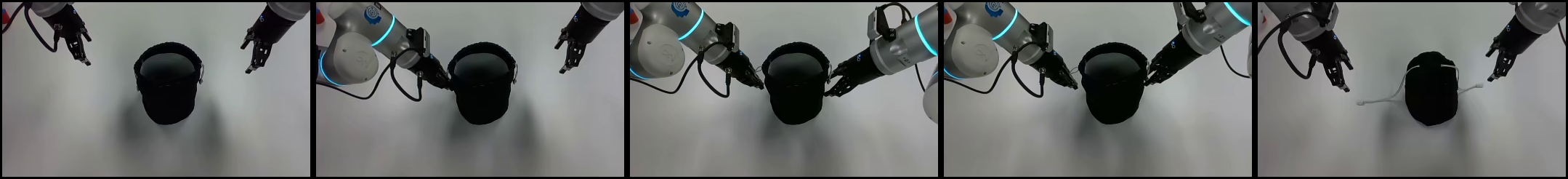} \\[2pt]
\shortstack[l]{Cup Stacking} & \includegraphics[width=\linewidth]{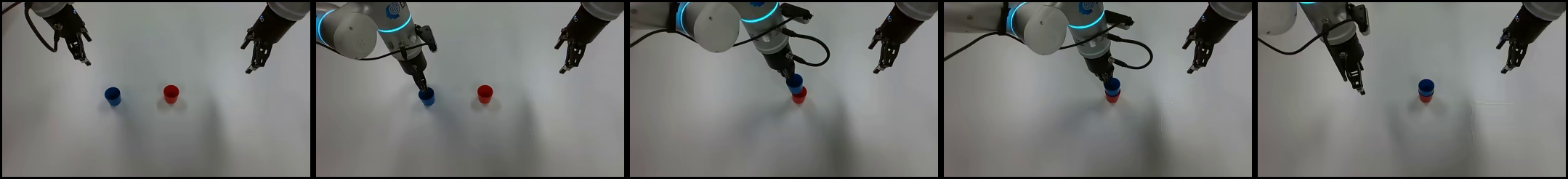} \\[2pt]
\noalign{\vskip2pt}
\multicolumn{2}{@{}l}{\textbf{AgileX NERO}} \\[1pt]
\shortstack[l]{Snack Packing} & \includegraphics[width=\linewidth]{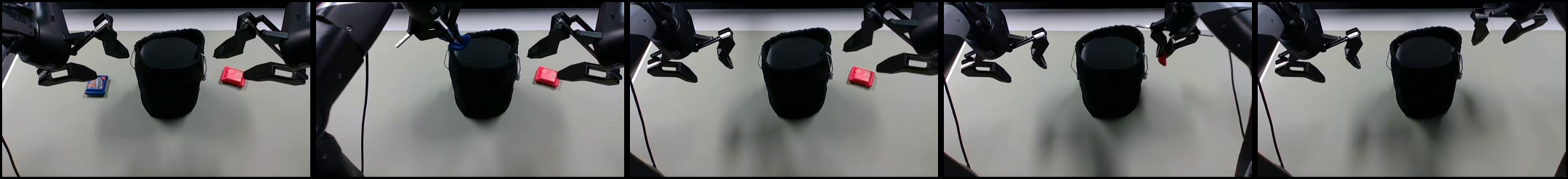} \\[2pt]
\shortstack[l]{Drawstring\\Tightening} & \includegraphics[width=\linewidth]{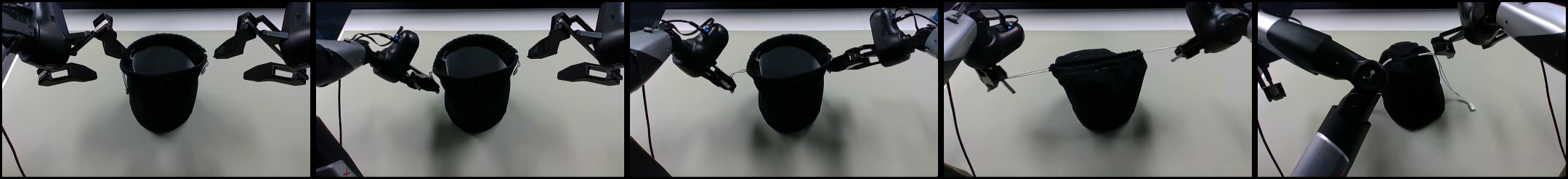} \\[2pt]
\shortstack[l]{Cup Stacking} & \includegraphics[width=\linewidth]{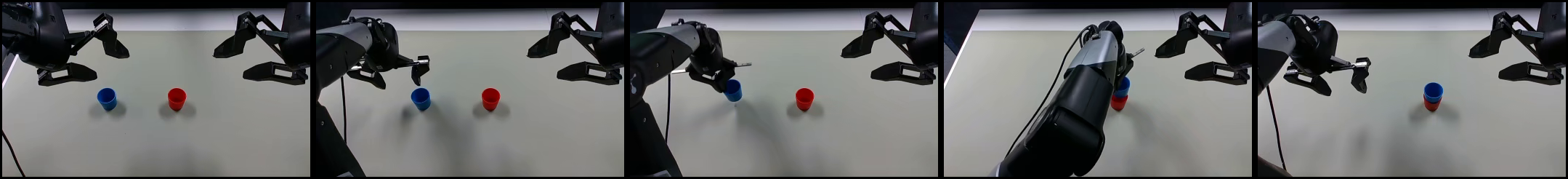} \\[2pt]
\noalign{\vskip2pt}
\end{tabularx}
\caption{\textbf{Head-camera task sequences across three embodiments.} Each platform performs Snack Packing, Drawstring Tightening, and Cup Stacking. Each row contains five chronologically ordered frames from one recorded task episode, including its first and last frames. These sequences show the policy-input viewpoint and the visual differences across embodiments.}
\label{fig:app-realworld-head}
\end{figure}

\FloatBarrier

\clearpage
\subsection{External-View Success and Failure Cases}
\label{app:realworld-external-views}
\begin{figure}[!ht]
\centering
\fontsize{8}{9.2}\selectfont
\setlength{\tabcolsep}{3pt}
\renewcommand{\arraystretch}{1.0}
\renewcommand{\tabularxcolumn}[1]{m{#1}}
\begin{tabularx}{\linewidth}{@{}>{\raggedright\arraybackslash}m{0.14\linewidth}>{\centering\arraybackslash}X@{}}
\multicolumn{2}{@{}l}{\textbf{Franka Research 3}} \\[1pt]
\shortstack[l]{Snack Packing\\Success} & \includegraphics[width=\linewidth]{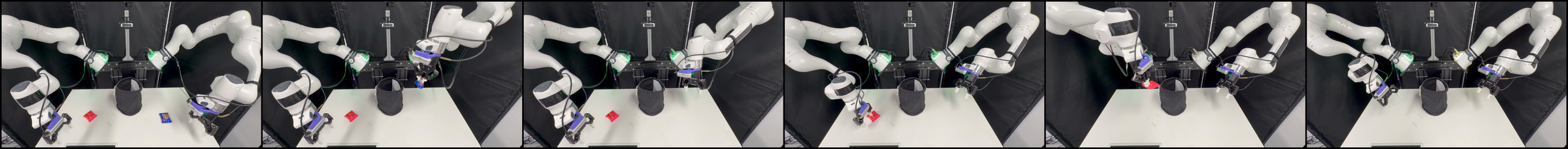} \\[2pt]
\shortstack[l]{Snack Packing\\Failure} & \includegraphics[width=\linewidth]{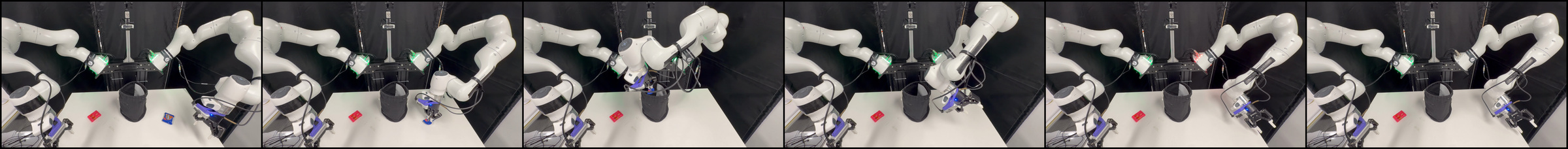} \\[2pt]
\shortstack[l]{Drawstring\\Tightening\\Success} & \includegraphics[width=\linewidth]{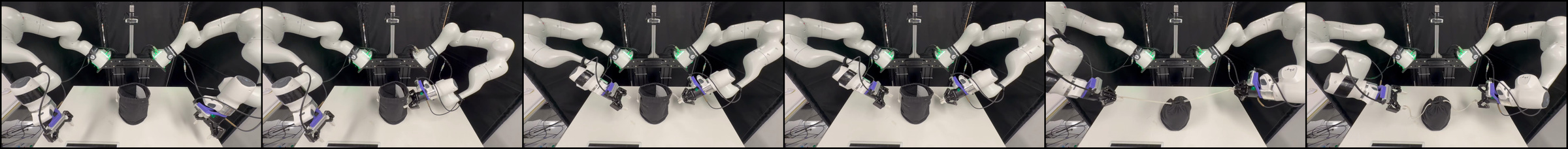} \\[2pt]
\shortstack[l]{Drawstring\\Tightening\\Failure} & \includegraphics[width=\linewidth]{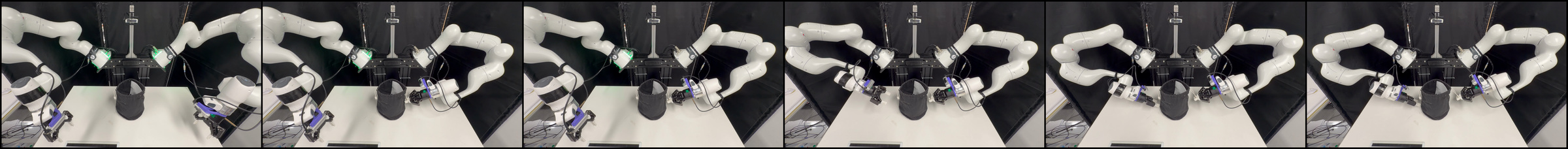} \\[2pt]
\shortstack[l]{Cup Stacking\\Success} & \includegraphics[width=\linewidth]{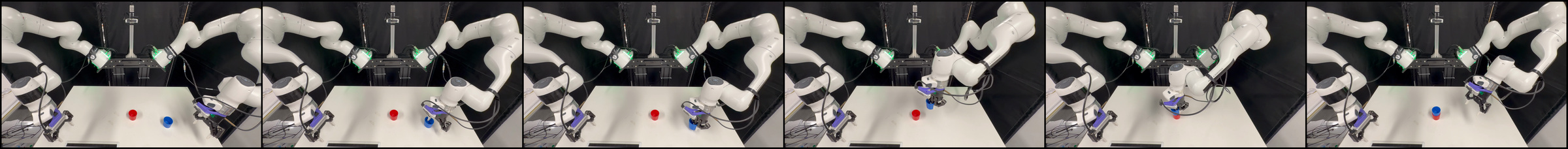} \\[2pt]
\shortstack[l]{Cup Stacking\\Failure} & \includegraphics[width=\linewidth]{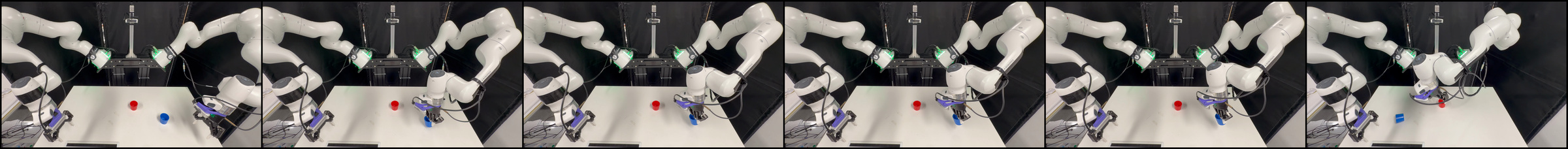} \\[2pt]
\noalign{\vskip2pt}
\multicolumn{2}{@{}l}{\textbf{Flexiv Rizon 4s}} \\[1pt]
\shortstack[l]{Snack Packing\\Success} & \includegraphics[width=\linewidth]{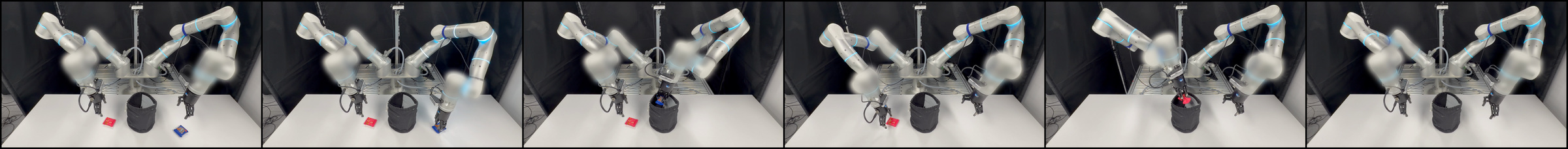} \\[2pt]
\shortstack[l]{Snack Packing\\Failure} & \includegraphics[width=\linewidth]{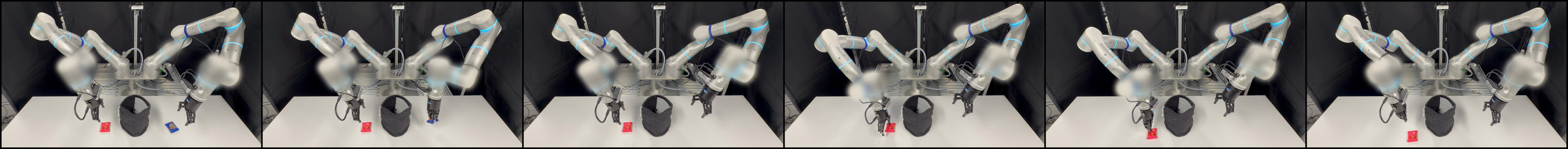} \\[2pt]
\shortstack[l]{Drawstring\\Tightening\\Success} & \includegraphics[width=\linewidth]{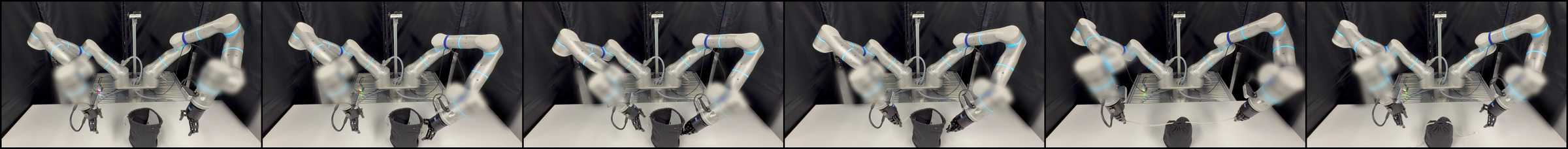} \\[2pt]
\shortstack[l]{Drawstring\\Tightening\\Failure} & \includegraphics[width=\linewidth]{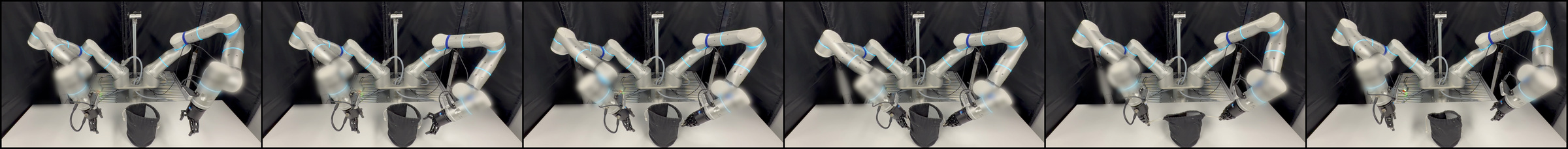} \\[2pt]
\shortstack[l]{Cup Stacking\\Success} & \includegraphics[width=\linewidth]{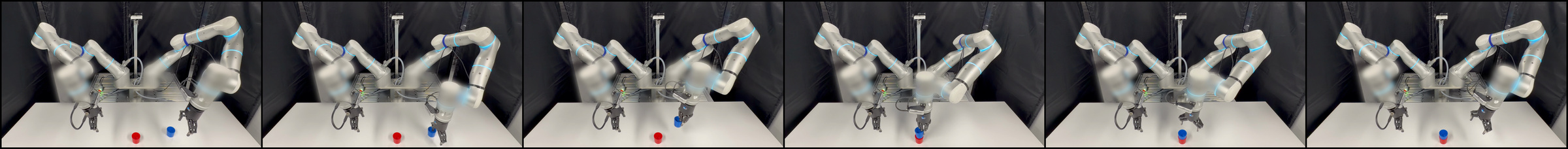} \\[2pt]
\shortstack[l]{Cup Stacking\\Failure} & \includegraphics[width=\linewidth]{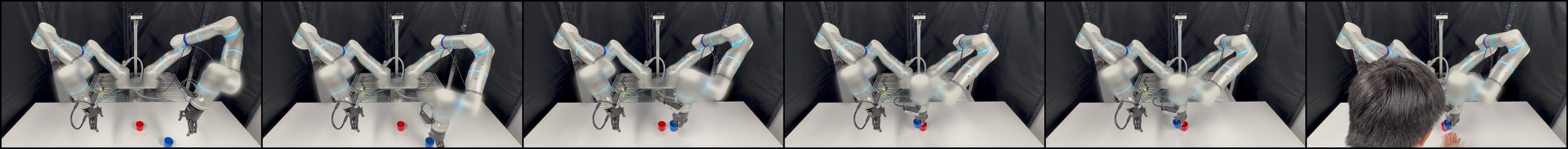} \\[2pt]
\noalign{\vskip2pt}
\end{tabularx}
\caption{\textbf{External-view success and failure cases: Franka Research 3 and Flexiv Rizon 4s.} For each task, paired rows show a successful execution and a failed execution. Each row shows six chronologically ordered frames from left to right, covering the robot configuration and task workspace.}
\label{fig:app-realworld-external}
\end{figure}
\FloatBarrier
\clearpage
\begin{figure}[!ht]
\centering
\fontsize{8}{9.2}\selectfont
\setlength{\tabcolsep}{3pt}
\renewcommand{\arraystretch}{1.0}
\renewcommand{\tabularxcolumn}[1]{m{#1}}
\begin{tabularx}{\linewidth}{@{}>{\raggedright\arraybackslash}m{0.14\linewidth}>{\centering\arraybackslash}X@{}}
\multicolumn{2}{@{}l}{\textbf{AgileX NERO}} \\[1pt]
\shortstack[l]{Snack Packing\\Success} & \includegraphics[width=\linewidth]{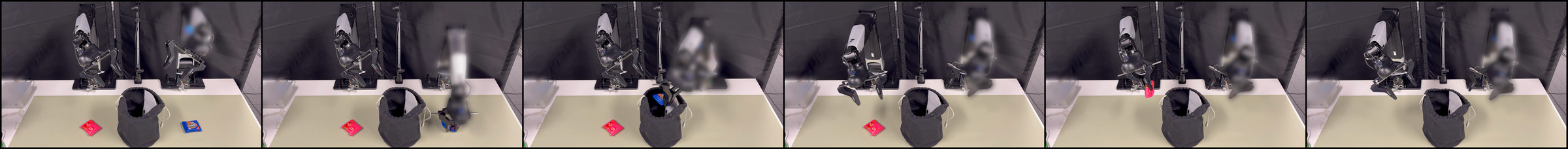} \\[2pt]
\shortstack[l]{Snack Packing\\Failure} & \includegraphics[width=\linewidth]{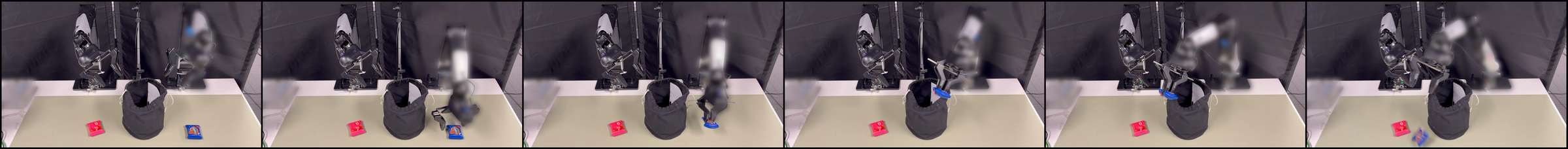} \\[2pt]
\shortstack[l]{Drawstring\\Tightening\\Success} & \includegraphics[width=\linewidth]{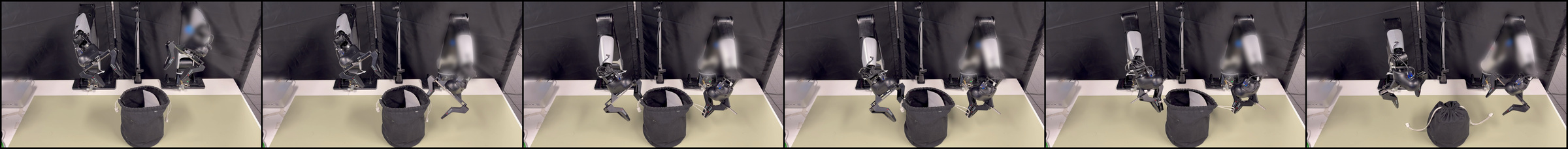} \\[2pt]
\shortstack[l]{Drawstring\\Tightening\\Failure} & \includegraphics[width=\linewidth]{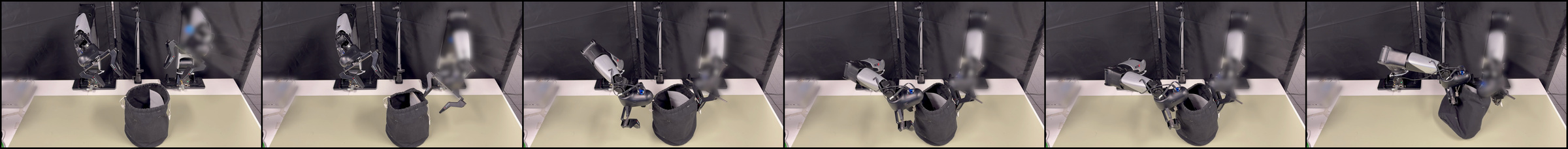} \\[2pt]
\shortstack[l]{Cup Stacking\\Success} & \includegraphics[width=\linewidth]{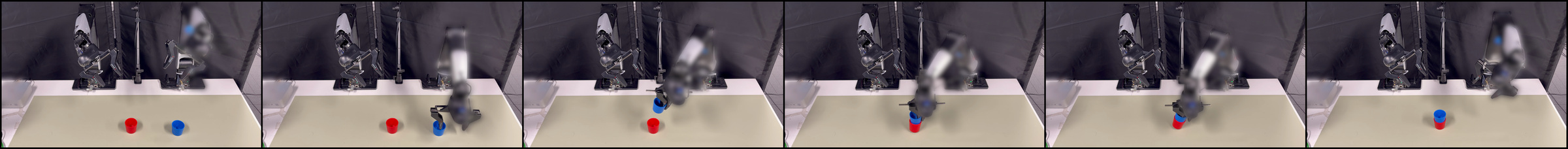} \\[2pt]
\shortstack[l]{Cup Stacking\\Failure} & \includegraphics[width=\linewidth]{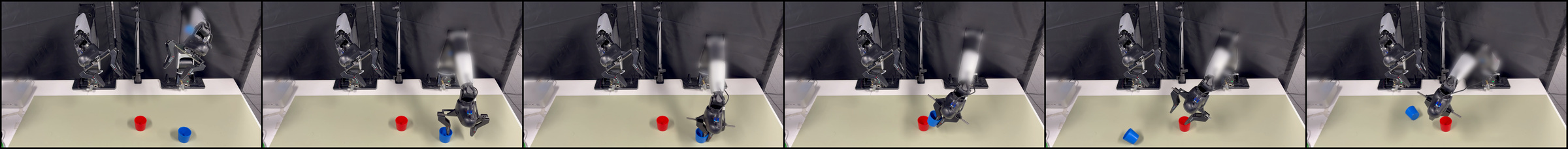} \\[2pt]
\noalign{\vskip2pt}
\end{tabularx}
\caption{\textbf{External-view success and failure cases: AgileX NERO.} For each task, paired rows show a successful execution and a failed execution. Each row shows six chronologically ordered frames from left to right, covering the robot configuration and task workspace.}
\label{fig:app-realworld-external-2}
\end{figure}

\FloatBarrier

\FloatBarrier
\end{document}